\documentclass{article}
\usepackage[T1]{fontenc}
\usepackage{graphicx,booktabs,tabularx,array}
\usepackage{amsmath,amssymb}
\usepackage{hyperref}

\usepackage[preprint]{icml2027}
\hypersetup{
  pdfsubject={Preprint on embodied recursive self-improvement},
  pdfauthor={Hanbo Ma, Xuanlu Zhao, Zezhi Tang, Zhongguo Li, Zhengtao Ding}
}
\renewcommand{\today}{4 December 2026}
\icmltitlerunning{Budgeted Recursive Self-Improvement in Embodied Agents}
\makeatletter
\newcommand{\printPreprintContact}{%
  \global\icml@noticeprintedtrue
  \begingroup
  \renewcommand{\thefootnote}{}%
  \footnotetext{\raggedright
    \hspace*{-\footnotesep}%
    \forloop{@affilnum}{1}{\value{@affilnum} < \numexpr\value{@affiliationcounter}+1\relax}{%
      \textsuperscript{\arabic{@affilnum}}\csname @affilname\arabic{@affilnum}\endcsname\\%
    }%
    Correspondence to: \icmlcorrespondingauthor@text.\\[3pt]%
    \Notice@String}%
  \endgroup
}
\makeatother
\begin{document}
\twocolumn[
  \icmltitle{What Carries Forward After Failure? Budgeted Recursive Self-Improvement in Embodied Agents}

  \begin{icmlauthorlist}
    \icmlauthor{Hanbo Ma}{manchester}
    \icmlauthor{Xuanlu Zhao}{ucl}
    \icmlauthor{Zezhi Tang}{ucl}
    \icmlauthor{Zhongguo Li}{seu}
    \icmlauthor{Zhengtao Ding}{manchester}
  \end{icmlauthorlist}
  \icmlaffiliation{manchester}{Department of Electrical \& Electronic Engineering, The University of Manchester, UK}
  \icmlaffiliation{ucl}{University College London, UK}
  \icmlaffiliation{seu}{School of Automation, Southeast University, Nanjing, China}
  \icmlcorrespondingauthor{\mbox{Hanbo Ma}}{hanbo.ma@postgrad.manchester.ac.uk}
  \icmlkeywords{Recursive Self-Improvement, Embodied Agents, Benchmarking, Budgeted Evaluation}
  \vskip 0.3in
]
\printPreprintContact
\begin{abstract}
An embodied agent can repair its current plan, revise how it acts, or revise how it proposes future repairs. We introduce EmbRSI-Bench, a paired benchmark for transfer and skill retention in recursive self-improvement (RSI), and a process evaluation that traces the cost, timing, and use of revisions. We develop shared Precondition-and-Goal Repair (PGR) and PRISM-RSI, which combines current-task repair with selective diagnosis and persistent updates. Four adapters disagree on 2,064 of 15,750 checkpoint--task pairs on EmbRSI-Bench. On 5,400 matched held-out plans across 15 checkpoints, PGR improves strict success by 15.02 percentage points without additional model calls. Matched model continuations expose both a cost of paid diagnosis under tight budgets and a bottleneck in obtaining distinct late improvers. In a scripted workcell with cached verification and immediate proposals, prioritizing feasible executor edits completes 29 more tasks and saves 316 environment steps under the same acquisition gate.
\end{abstract}

\section{Introduction}
\begin{figure*}[!t]
  \centering
  \includegraphics[width=0.90\textwidth]{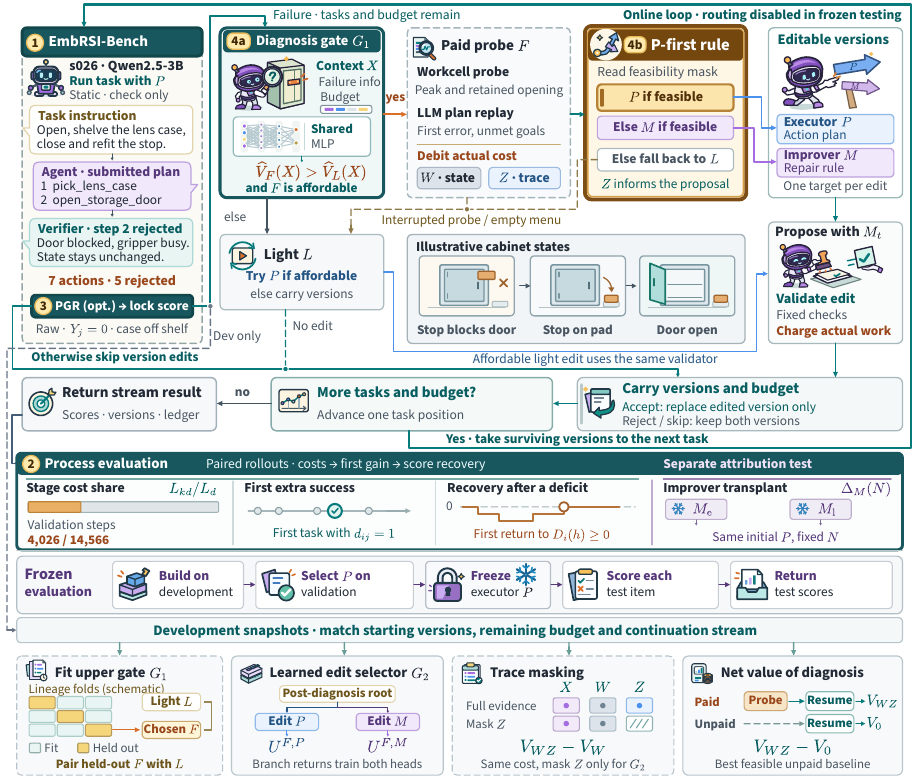}
  \caption{EmbRSI-Bench and PRISM-RSI. \textbf{(1)} The benchmark pairs inherited and reset states for transfer and replays old skills for retention. The opening failure comes from the check-only trace for \texttt{s026}. \textbf{(2)} Paired continuations track stage costs, first gain and score recovery. Fixed-recipient swaps isolate improver version effects. \textbf{(3)} Optional shared PGR can repair the current plan before score lock. \textbf{(4a)} After a locked failure with tasks and budget remaining, $G_1$ chooses light recovery or affordable diagnosis. \textbf{(4b)} The paid rule selects a feasible $P$ edit or, if unavailable, a feasible $M$ edit. An interrupted probe or empty menu falls back to $L$ after charging the probe cost. Accepted edits and the remaining budget carry forward. The lower panels show frozen evaluation, gate training and diagnostic controls. Curves and edits are schematic. The validation share is from Table~\ref{tab:phase-steps}. The cabinet inset shows schematic states for removing the stop and opening the door.}
  \label{fig:prism-d}
\end{figure*}

A failed task can expose a defect in an embodied agent's plan, execution policy, or revision procedure. In a recorded cabinet task, the agent tries to open a blocked door while its gripper is occupied (Figure~\ref{fig:prism-d}\,(1), Appendix~\ref{app:sample}). Reordering actions can repair this attempt. Editing the executor $P$ can change later plans. Editing the improver $M$ can change how later repairs are produced, which is the recursive step \citep{stop,hyperagents}. Diagnosis and persistent edits compete with execution for the remaining environment budget. PGR uses a separately metered symbolic check allowance.

Prior evaluations measure skill transfer, transferred improvers, and retained physical experience \citep{libero,flexrsi,physrsi}. Existing adaptation methods search programs, harnesses, or prompts \citep{dgm,hyperagents,metaharness,gepa}. A higher final score can reflect a stronger starting executor, a better improver, or more opportunities to retry. We separate these explanations by restoring the same failed state, letting each branch pay for its own actions, and tracing when a validated revision first affects a later task.

The Embodied RSI Benchmark (EmbRSI-Bench) specifies the common evaluation protocol. Each domain supplies actions, observations, a reset procedure, and a verifier. The current implementation uses replayable manipulation tasks and a scripted workcell. The same protocol specifies what a navigation or whole-body control implementation must provide \citep{vlnece,humanoidbench}. We make four contributions.

\textbf{(1) EmbRSI-Bench.} The benchmark compares inherited and reset state on held-out mechanisms and replays old tasks to measure retention. Four frozen adapters with similar total scores disagree on 2,064 checkpoint--task pairs (Table~\ref{tab:frozen-benchmark}).

\textbf{(2) Process evaluation and version attribution.} Matched continuations measure stage cost, first gain, score recovery, and cost to target. Fixed-recipient swaps isolate the improver version. The ledger distinguishes proposal, acceptance, and first use. In the prospective language-model study, none of 216 donor streams yields a distinct late improver, locating the bottleneck at version acquisition (Table~\ref{tab:process-results}).

\begin{samepage}
\textbf{(3) Shared Precondition-and-Goal Repair (PGR).} PGR searches around missing preconditions and unmet goals and accepts a replacement only after verified replay within the original cap. The same module improves all four baseline adapters on fixed plans. In a separate 15-checkpoint replay, PGR raises strict success by 15.02 percentage points without further model calls (Tables~\ref{tab:shared-repair-models} and~\ref{tab:shared-patch-results}).
\par\end{samepage}

\begin{samepage}
\textbf{(4) PRISM-RSI for budgeted self-improvement.} PRISM-RSI combines PGR with learned diagnostic acquisition and persistent edits. After paid diagnosis it prioritizes a feasible executor edit ($P$-first). In the cached workcell with immediate proposals, the rule adds 29 completions and saves 316 steps under the same acquisition gate. Holding the edit rule fixed, learned acquisition adds 59 completions and saves 350 steps over mandatory diagnosis (Table~\ref{tab:routing-results}).
\par\end{samepage}

Table~\ref{tab:related-overview} compares EmbRSI-Bench with prior evaluation protocols and PRISM-RSI with four adaptation methods. We chose HyperAgents and DGM for program revision and Meta-Harness and GEPA for harness and prompt search. All four adapters use the same execution and verification interface (Appendix~\ref{app:related}).

\begin{table}[!ht]
\centering
\caption{Evaluation protocols and adaptation methods.}
\label{tab:related-overview}
\small
\setlength{\tabcolsep}{3pt}
\renewcommand{\arraystretch}{0.96}
\begin{tabularx}{\columnwidth}{@{}l>{\raggedright\arraybackslash}Xr@{}}
\toprule
\multicolumn{3}{@{}l}{\textbf{A. Evaluation (Contributions 1 and 2)}} \\
Protocol & Control & Scope \\
\midrule
LIBERO~\citeyearpar{libero} & Task sequence & $T,R$ \\
Flex-RSI~\citeyearpar{flexrsi} & Frozen improver & $M$ \\
PhysRSI-eval~\citeyearpar{physrsi} & Workspace history & $T,C$ \\
Recursia~\citeyearpar{recursia} & Skill stack & $T,R$ \\
RPSI-Nav~\citeyearpar{rpsinav} & Improver reset & $M$ \\
\textbf{EmbRSI-Bench} & Matched branches & $T,R,M,C$ \\
\bottomrule
\end{tabularx}
\par\smallskip
\begin{tabularx}{\columnwidth}{@{}l>{\raggedright\arraybackslash}Xcc@{}}
\toprule
\multicolumn{4}{@{}l}{\textbf{B. Adaptation (Contributions 3 and 4)}} \\
Method & Mechanism & PGR & Paired gate \\
\midrule
DGM~\citeyearpar{dgm} & $P$ archive & $\oplus$ & -- \\
HyperAgents~\citeyearpar{hyperagents} & $P,M$ archive & $\oplus$ & -- \\
Meta-Harness~\citeyearpar{metaharness} & Harness search & $\oplus$ & -- \\
GEPA~\citeyearpar{gepa} & Prompt search & $\oplus$ & -- \\
\textbf{PRISM-RSI} & $P$-first routing & $\checkmark$ & $\checkmark$ \\
\bottomrule
\end{tabularx}
\par\smallskip
{\footnotesize\raggedright $T$ transfer, $R$ retention, $M$ improver, $C$ cost/timing. $\oplus$ marks added repair. See Appendix~\ref{app:related}.\par}
\end{table}
\section{Embodied RSI: Problem and Evaluation}
\label{sec:setup}

\subsection{Task Stream and Scoring}
\label{sec:benchmark}
Let $\omega=(\omega_1,\ldots,\omega_H)$ be an externally drawn stream of embodied tasks. Each task specifies an instruction, an initial-state distribution, observation and action interfaces, and a fixed evaluator. Actions include control inputs and skill calls. The evaluator records the trajectory $\tau_j=(s_{j,0},a_{j,1},\ldots,s_{j,K_j})$ and computes the score $Y_j$.
\begin{equation}
Y_j=\mathbf 1\!\left\{g_j(s_{j,K_j})\land L_j(\tau_j)\land D_j(\tau_j)\right\}.
\label{eq:task-score}
\end{equation}
The terminal predicate $g_j$ specifies success. The predicates $L_j$ and $D_j$ specify trajectory constraints and required milestone orderings, respectively, taking value one where unconstrained. The evaluator supplies these predicates. The agent acts on observations, which may reveal only part of $s_{j,k}$. For example, a verifier can impose ordering in manipulation, path constraints in navigation, or stability requirements in whole-body control \citep{robocasa,vlnece,humanoidbench}. Each backend needs its own validated evaluator.

Let $\pi$ govern task execution and adaptation. Under an initial budget $B$ and horizon $H$, the objective counts each completed task once
\begin{equation}
J^\pi(B,H)=\mathbb E_{\omega,\pi}\!\left[\sum_{j=1}^H Y_j^\pi\right].
\label{eq:objective}
\end{equation}
The primary budget covers execution, diagnosis, proposal, and validation. Starting at $b_0=B$, an operation costs $c_i$ and leaves $b_{i+1}=b_i-c_i$. Each operation reserves its maximum charge before it runs. Unserved tasks count as failures. Every comparison shares the primary cap and the declared auxiliary limits. Steps, model tokens, and elapsed time retain separate units.

\subsection{Editable System and Paired Checkpoints}
The executor $P$ maps instructions and observations to actions or skills. The improver $M$ proposes revisions to $P$ or its own proposal procedure. Accepted revisions to $M$ can change how subsequent revisions are generated, enabling recursive improvement. After a task score is locked, the scheduler $G$ decides whether to intervene, whether to obtain diagnostic evidence and which program to edit. At decision $t$, the evaluator retains the snapshot $S_t$ and releases the public context $X_t$:
\begin{equation}
\begin{split}
S_t &=(s_t^{\rm env},P_t,M_t,\mathcal N_t,\mathcal V_t,
                    \mathcal H_t,b_t,H_t),\\
X_t &=(\phi(S_t),b_t,H_t).
\end{split}
\label{eq:snapshot}
\end{equation}
The snapshot contains the environment, programs, permitted notes, version archive, history, remaining budget and remaining tasks. The projection $\phi$ excludes hidden future tasks, reference plans and alternative branch outcomes. On evidence $I_t$ with target $\ell\in\{P,M\}$, the current improver proposes $\tilde v\sim M_t(\cdot\mid I_t,\ell)$. A fixed validator checks the candidate in isolation. Acceptance replaces the target, while rejection retains its parent. When applicable, shared plan repair is executed before the score lock (Section~\ref{sec:shared-repair}).

The protocol requires observable outcomes, independently editable components, fixed validators and metered operations. Paired evaluation additionally requires restorable checkpoints or equivalent reproducible resets, matched tasks and controlled exogenous randomness. The repair layer additionally requires inspectable plans and checkable transitions.

\subsection{Transfer and Retention}
At a prespecified checkpoint, fork each lineage $i$ into an inheritance arm and an arm that resets the programs and permitted memory. Specify the reset versions and cleared fields before the comparison. Match tasks, resources, and external random keys. Freeze updates and score each probe independently on its first attempt. For group $g$, the matched transfer statistic is
\begin{equation}
\widehat T_g=\frac{1}{n}\sum_{i=1}^{n}
  (A_{i,g}^{\rm keep}-A_{i,g}^{\rm reset}).
\label{eq:transfer}
\end{equation}
Let $A_{i,g}$ be the first-attempt success mean for the prespecified probes of group $g$ in lineage $i$. The contrast measures the joint effect of inherited state on immediate execution. Mechanism-held-out groups test transfer to unfamiliar task structures. To measure retention, run the same old skills from matched early and late checkpoints under the frozen probe protocol. Report both the paired change in pass rate and early-pass/late-fail transitions, since the net change can conceal simultaneous gains and regressions. Inference uses independent lineages as the units of pairing.

\subsection{Benchmark Instantiation and Splits}
EmbRSI-Bench currently uses resettable manipulation tasks with replayable plans. It includes curated and procedurally generated collections, with separate development, test, and old-skill splits. The test split holds out entire mechanisms to probe transfer to unfamiliar structures. Appendices~\ref{app:workcell-detail} and~\ref{app:sample} give the splits and a complete task record.

\section{Process Evaluation and Attribution}
\label{sec:process}

We run two matched experiments to locate the source of a gain (Figure~\ref{fig:prism-d}\,(2)). Paired continuations trace each branch from a scored failure to later task outcomes. Fixed-recipient swaps isolate the effect of a supplied improver from the starting executor and memory.

\subsection{Matched Continuations and Stage Costs}
For pair $i$, both branches start from the same failure snapshot and remaining budget. They receive the same future tasks and external random keys, observe their own outcomes, and pay for their own operations. To isolate the first edit, vary only the opening decision and then use the same rule. To compare deployment policies, apply each policy throughout the stream. Tasks left undone score zero within the common horizon $H_i$.

For event $r$ in arm $g$, record its stage $z(r)$, applicable version identifiers, and charge $c^g_{ird}$ for resource $d$. For additive resources, the stage bill, total bill, and pooled stage share are
\begin{equation}
\begin{aligned}
 L^g_{ikd}&=\sum_{r:z(r)=k}c^g_{ird},\qquad L^g_{id}=\sum_k L^g_{ikd},\\
 w^g_{kd}&=\frac{\sum_i L^g_{ikd}}{\sum_i L^g_{id}}\quad
              \text{for }\sum_i L^g_{id}>0.
\end{aligned}
\label{eq:process-ledger}
\end{equation}
Figure~\ref{fig:prism-d} writes the pooled share as $L_{kd}/L_d$. Stages include execution and scoring, diagnosis, proposal, validation, commit, and routing. The paired difference $L^1_{ikd}-L^0_{ikd}$ measures spending change in the original unit. Count failed calls, retries and timeouts. Keep steps and tokens in separate ledgers. Measure wall time end to end, using interval unions for each stage under concurrency. Version identifiers distinguish acceptance from first use, which can occur in different tasks.

\subsection{First Gain, Score Recovery, and Cost to Target}
Write $Y^g_{ij}$ for the locked outcome on future task $j$. The extra success on that task and the cumulative lead through $h$ are
\begin{equation}
 d_{ij}=Y^1_{ij}-Y^0_{ij},\qquad D_i(h)=\sum_{j=1}^h d_{ij}.
\label{eq:process-prefix}
\end{equation}
With all task indices restricted to $1,\ldots,H_i$, define the first gain, first deficit, and first recovery,
\begin{equation}
\begin{aligned}
 T_i^+&=\min\{j:d_{ij}=1\},\quad
 T_i^-=\min\{h:D_i(h)<0\},\\
 T_i^{\rm rec}&=\min\{h>T_i^-:D_i(h)\geq0\}.
\end{aligned}
\label{eq:process-event-times}
\end{equation}
An empty set gives $+\infty$ in the observed window. First gain records a one-task advantage. Score recovery records a return to parity after a cumulative deficit and is sustained if $D_i(k)\geq0$ for all subsequent positions through $H_i$. We report streams that never trail separately and retain all streams in the event-frequency denominator. These times depend on trajectory pairing. At horizon $h$, average $D_i(h)$ over all assigned pairs with $H_i\ge h$ to estimate a mean lead (Appendix~\ref{app:identities}).

To assess resource efficiency, separately compare the primary spend at a prespecified success target $q$. Let $C_i^g(h)$ be spend through the score lock of task $h$:
\begin{equation}
 K_i^g(q) =
 \inf\{C_i^g(h):\textstyle\sum_{j=1}^h Y^g_{ij}\geq q\}.
\label{eq:process-cost-quality}
\end{equation}
Use $+\infty$ for an unattained target. The attainment curve $\Pr(K_i^g(q)\le c)$ compares the fraction reaching the target within cost $c$, including budget-exhausted runs.

\subsection{Attributing Gains to the Improver}
\label{sec:improver-transplant}

Let $\mu_{uv}$ be the mean number of later completions for initial executor $P_u$ and improver $M_v$, with $u,v\in\{\mathrm e,\mathrm l\}$ for early and late versions. Cross compatible versions at the same recipient distribution, notebook, validator, budget and continuation rule. The change between intact systems is
\begin{align}
 \mu_{\mathrm{ll}}-\mu_{\mathrm{ee}}
 &=\delta_P+\delta_M+\iota,\label{eq:process-crossed}\\
 \iota &= (\mu_{\mathrm{ll}}-\mu_{\mathrm{le}})
          -(\mu_{\mathrm{el}}-\mu_{\mathrm{ee}}),\notag
\end{align}
where $\delta_P=\mu_{\mathrm{le}}-\mu_{\mathrm{ee}}$ and $\delta_M=\mu_{\mathrm{el}}-\mu_{\mathrm{ee}}$ change one component at its early counterpart. The intact-system contrast alone leaves $\delta_P$, $\delta_M$, and $\iota$ unidentified. The two mixed-version arms supply the missing comparisons.

The fixed-recipient transplant instead starts both arms at the same reference $P^\star,N$, holds $M_g$ and $N$ fixed, and matches initial evidence and proposal caps. For one proposal, let $R_i^g$ be the fresh-replay verdict after applying the shared validator. A rejected or absent proposal leaves the parent in use. In a separate stream test, accepted $P$ edits persist and $U_i^{g,N}$ counts subsequent successes. For $g\in\{\mathrm e,\mathrm l\}$, the effects at this recipient are
\begin{equation}
\begin{aligned}
 \Delta_M^{(1)}(P^\star,N)&=\mathbb E[R_i^{\mathrm l}-R_i^{\mathrm e}],\\
 \Delta_M(N)&=\mathbb E[U_i^{\mathrm l,N}-U_i^{\mathrm e,N}]
                  \quad\text{at }P^\star .
\end{aligned}
\label{eq:process-transplant}
\end{equation}
Average over all assigned trials within each test. The first contrast measures one-proposal efficacy. The second includes the downstream effects of accumulating edits. Report old skills that change from pass to fail among initially passing probes. The donor sampling rule determines the scope of the estimate. A contrast among selected scripted donors applies to those donors. A prospective comparison retains all donors, including any with identical early and late versions, and reports the frequency of distinct versions. When comparing policies that build successors, we record donor acquisition separately from recipient deployment.

\section{PRISM-RSI: Verified Repair and Budgeted Adaptation}
\label{sec:prism}

PRISM-RSI makes two decisions at different points in a task stream (Figure~\ref{fig:prism-d}). Before score lock, shared repair changes the current plan. After a locked failure, the router can initiate an edit to $P$ or $M$ for later tasks. Paired continuations supply training targets for this second decision.

\subsection{Precondition-and-Goal Repair (PGR)}
\label{sec:shared-repair}

PGR takes the parsed plan $p$, the public initial state $s_0$, the goal predicates, the actions' preconditions and add/delete effects, and the original execution cap $K_{\max}$. It returns the plan that the verifier will score. Any planner that submits the same action representation can use it. PGR builds on plan repair and verifier-backed planning \citep{fox2006planrepair,kambhampati24a}. Its search is driven by the prefix states and residual goals of a submitted plan.

\paragraph{Local search.}
Replay $p$ from $s_0$. A rejected action consumes a step and leaves the state unchanged. Return $p$ if the replay passes. Otherwise, read missing preconditions from the states before rejected actions and unmet goals from the final state. The single-edit stage moves a prerequisite action forward, inserts one, or substitutes an action with the same goal effect. If this fails, PGR extends the original and failed candidates. It can insert a chain of at most two actions, substitute an action that serves a later dependency, act before a required condition disappears, finish an omitted ending, or drop a step that left the state unchanged. It expands traces with fewer unmet goals and rejected actions first. Each candidate replays from $s_0$ under $K_{\max}$. Return the first passing candidate or retain $p$ if the search ends without one.

\paragraph{Acceptance and work.}
Let $\mathrm V$ be the binary verdict of the same deterministic verifier from $s_0$ under $K_{\max}$. For the returned plan $p'$,
\begin{equation}
 \mathrm V(p')\ge \mathrm V(p),\quad
 p'\ne p\ \Longrightarrow\ \mathrm V(p')=1.
 \label{eq:pgr-preservation}
\end{equation}
The acceptance rule retains a passing input and accepts a replacement only after a passing replay. The two stages share eight candidate replays and 384 transition checks. Reserve enough checks for the original replay under $K_{\max}$. Inspection and candidate replay consume the same allowance. The extension caps its accumulated edit cost at three. PGR records these costs separately from executed steps and uses no further model call. Equation~\eqref{eq:pgr-preservation} applies to the verifier that actually selects the candidate. When repair uses native scoring, strict success is measured separately. The guarantee concerns accepted changes under this verifier and budget. Search can still miss repairs outside its neighborhood (Appendix~\ref{app:shared-repair}).

\subsection{Post-Score Decisions and Their Returns}
\label{sec:prism-decisions}

Once task $j$ is scored, PRISM-RSI observes $X_t$, the public view of the failed state, the available budget and the number of tasks left. It can edit the execution program $P$ or the improver $M$. A successful $P$ edit changes the executor for the next task. A successful $M$ edit changes how future patches are proposed and can affect execution through an accepted $P$ patch. Our routing objective counts the tasks completed after the decision under the remaining budget in Equation~\eqref{eq:objective}.

\paragraph{Feasible edits.}
The domain supplies a reserved cost $\bar c(a;S_t)$ for proposal and validation, with $+\infty$ for an unavailable edit. At snapshot $S_t$ with remaining budget $b_t$, the feasible edit menu is
\begin{equation}
 \mathcal A_t=\{a\in\{P,M\}:\bar c(a;S_t)\le b_t\}.
 \label{eq:prism-feasibility}
\end{equation}
Each attempt deducts its realized cost $c\le\bar c$, including failed attempts. Thus every update preserves nonnegative budget. Recompute the menu after any diagnostic charge. The validator commits at most the requested component per edit.

\paragraph{Direct routing (PRISM-S).}
For a development failure $i$, restore the same snapshot for each feasible first edit. Each branch pays for its edit, then follows the common continuation rule with its own state and feedback. Match the external task keys. Let $U_i^a=\sum_{j=1}^{H_i}Y_{ij}^a$ be the remaining successes in branch $a$, including zeros for unserved tasks. The conditional value is $Q_a(x)=\mathbb E[U_i^a\mid X_i=x]$ on the feasible support. On $n$ complete feasible pairs, fit two outputs of a shared network by
\begin{equation}
 \mathcal L(\theta)=\frac{1}{2n}\sum_{i=1}^n\sum_{a\in\{P,M\}}
 (\widehat Q_a(X_i;\theta)-U_i^a)^2 .
 \label{eq:prism-loss}
\end{equation}
At deployment PRISM-S selects the feasible edit with the larger estimate, and retains the parent versions when the menu is empty. Routing by predicted return follows the cost-quality decision structure of model routing \citep{ong2025routellm}. Here a decision changes a program used on future tasks, and each target reflects the resources that decision leaves for those tasks.

To characterize when conditioning on $X$ helps, restrict to roots with both edits feasible. Let $\Delta=Q_M(X)-Q_P(X)$ and $[z]_+=\max(z,0)$. Relative to always editing $P$, the oracle selector gains $\mathbb E[\Delta_+]$, and the best fixed edit gains $[\mathbb E\Delta]_+$. At equal selection cost the difference is
\begin{equation}
 \mathbb E[\Delta_+]-(\mathbb E\Delta)_+
 =\tfrac12(\mathbb E|\Delta|-|\mathbb E\Delta|).
 \label{eq:prism-routing-value}
\end{equation}
It is positive exactly when both signs occur with positive probability. A wrong choice loses $|\Delta|$ in expected completions at that root.

\subsection{Paid Diagnosis and Edit Selection (PRISM-D)}
\label{sec:prism-d}

\paragraph{Acquisition and execution.}
The acquisition gate $G_1$ estimates $\widehat V_L(X)$ and $\widehat V_F(X)$ from the pre-diagnostic context. It selects $F$ if affordable and $\widehat V_F(X)>\widehat V_L(X)$. The paid target is the observed return from following $g_2$ after diagnosis, with the shared fallback when required (Section~\ref{sec:prism-deployment}). In the workcell, $L$ attempts an affordable direct $P$ edit from the original evidence. After paying for $F$, observe $W$ (completion status, residual budget and feasible edits) and $Z$ (diagnostic trace). The learned lower selector compares feasible edit values using $(X,W,Z)$. Our deployment rule gives feasible $P$ priority, then feasible $M$. Both lower rules pass $Z$ to the proposer of the selected edit. An interrupted probe or empty menu invokes the shared $L$ with the fees already charged.

\paragraph{Selection value and acquisition value.}
At a fixed root $X=x$, let $q_a=\mathbb E[U^{F,a}\mid x,W,Z]$ be the value of preferring $a$ after the probe. If only one edit is feasible, both preferences take it. Both use the same fallback and proposer evidence. The optimal values with different information at the selector are
\begin{equation}
\begin{aligned}
 V_{\rm pre}&=\max_a\mathbb E[q_a],\quad
 V_W=\mathbb E_W\!\left[\max_a\mathbb E[q_a\mid W]\right],\\
 V_{WZ}&=\mathbb E_{W,Z}\!\left[\max_a q_a\right].
\end{aligned}
\label{eq:prism-info-values}
\end{equation}
All expectations in Equation~\eqref{eq:prism-info-values} condition on $X=x$ and the shared paid procedure. The optimal selector with $Z$ can implement any rule using $W$ alone, so $V_{WZ}-V_W\ge0$ (Appendix~\ref{app:identities}). Denote the best feasible unpaid value by $V_0(x)$. The value of purchasing the diagnostic is
\begin{equation}
\begin{aligned}
 V_{WZ}-V_0={}&(V_{WZ}-V_W)+(V_W-V_{\rm pre})\\
              &+(V_{\rm pre}-V_0).
\end{aligned}
\label{eq:prism-info-net}
\end{equation}
The first two terms isolate information available to the selector after payment. The last bundles the probe charge, changed feasibility, and evidence passed to the proposer. These are optimal-policy quantities. We assess learned and fixed selectors separately under matched charges.

\paragraph{When the lower rule matters.}
At a shared paid root, let $D$ be the event that the probe completes, both edits are feasible, and the learned selector picks $M$. Only then does $P$-first change the action. Under the same continuation after that action, the expected change is $\mathbb E[\mathbf 1_D(q_P-q_M)\mid X=x]$. Evaluation of repeated routing uses full matched streams because an edit also changes the states at which later decisions are made.

\subsection{Acquisition Learning and State Updates}
\label{sec:prism-deployment}

\paragraph{Cross-fitted acquisition targets.}
The upper gate estimates the return of a probing policy from the information available before probing. At each development failure $i$, observe $U_i^L$ from the light route. When the budget permits, run one probe. Fork the state after charging for it, then measure the return $U_i^{F,a}$ of each feasible edit $a$. If the probe is interrupted or no edit is feasible, record the return from the fallback after paying for the probe. Each continuation pays for its own operations and uses the same external task keys.

Let $k(i)$ be the fold of failure $i$'s lineage, and let $a_i=g_2^{(-k(i))}(X_i,W_i,Z_i)$ be the edit selected from the post-probe menu by a lower gate trained on the other folds. Use the shared fallback as $a_i$ when required. For the set $\mathcal I$ of roots with both observed targets, define
\begin{align}
 y_i^L&=U_i^L,\qquad y_i^F=U_i^{F,a_i},\label{eq:prism-acquisition-label}\\
 \mathcal L_1(\theta)&=
 \sum_{i\in\mathcal I}\sum_{r\in\{L,F\}}
 (\widehat V_r(X_i;\theta)-y_i^r)^2 .
 \label{eq:prism-acquisition-loss}
\end{align}
The paid target includes the probe charge, including on fallback. The light target starts from the unpaid root. After fitting $G_1$, we refit the learned lower selector on all development lineages. The executor-first contrast holds this fitted $G_1$ fixed to isolate the choice of lower rule. Its realized paid return can therefore differ from the return used to train the gate.

\begin{figure*}[!t]
\centering
\includegraphics[width=\textwidth]{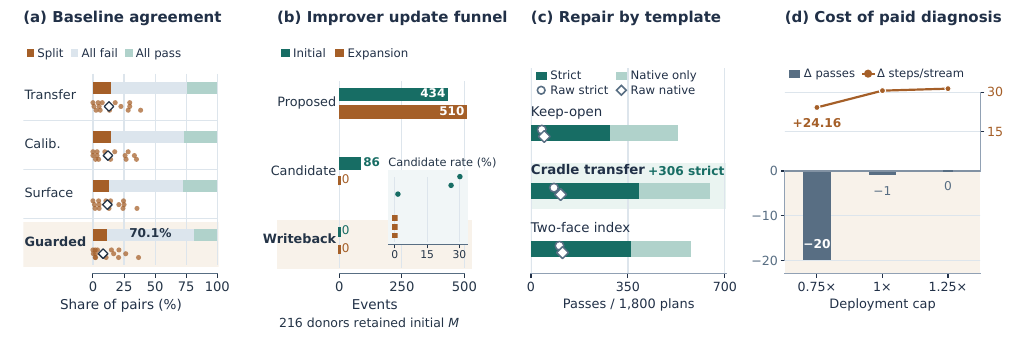}
\caption{Paired experimental evidence. (a) Frozen baseline agreement by task mechanism. (b) Improver proposals, validation, and writeback. (c) Native and strict PGR outcomes by held-out template. (d) Paid diagnosis versus direct repair across budget caps.}
\label{fig:gpu-evidence}
\end{figure*}

\paragraph{Online state transition.}
Lock the task score after any PGR repair. If the task fails and both tasks and budget remain, the frozen router chooses a route using the observed context. The current improver uses the available evidence to propose the chosen edit. The resulting program pair is
\begin{equation}
 (P^+,M^+)=
 \begin{cases}
  (\widetilde P,M), & P\text{ edit accepted},\\
  (P,\widetilde M), & M\text{ edit accepted},\\
  (P,M), & \text{otherwise}.
 \end{cases}
 \label{eq:prism-commit}
\end{equation}
The next task uses the resulting programs and residual budget $b_t-c_t$, where $c_t$ includes all incurred post-score charges. Appendix~\ref{app:method-routes} specifies the network, feature encoding and deployment procedure.
\section{Experiments}
\label{sec:experiments}

We first compare skill profiles on EmbRSI-Bench, then use matched continuations and transplants to locate gains and costs. Finally, we isolate shared repair and the two routing decisions. Native success requires goal attainment. Strict success also requires a replay without rejected actions. Intervals preserve task or stream identities across paired arms (Appendix~\ref{app:gpu-panel}).

\subsection{RQ1. Skill Profiles and Transfer}
\label{sec:frozen-benchmark-results}

\begin{table}[!ht]
\centering
\caption{Frozen execution and skill retention on EmbRSI-Bench.}
\label{tab:frozen-benchmark}
\small
\setlength{\tabcolsep}{2.2pt}
\begin{tabularx}{\columnwidth}{@{}>{\raggedright\arraybackslash}Xrrrrr@{}}
\toprule
& Small & \multicolumn{3}{c}{15,750 checkpoint--task pairs} & Old skills \\
\cmidrule(lr){2-2}\cmidrule(lr){3-5}\cmidrule(l){6-6}
Executor & Pass/24 & Pass & Gain & Loss & Regressed \\
\midrule
Reference & 7 & 4,683 & -- & -- & 0/653 \\
HyperAgents & 8 & 4,725 & 365 & 323 & 42/651 \\
DGM & 8 & 4,709 & 489 & 463 & 45/650 \\
Meta-Harness & 8 & 4,760 & 544 & 467 & 63/663 \\
GEPA & 8 & 4,752 & 541 & 472 & 74/651 \\
\midrule
\multicolumn{5}{@{}l}{Any disagreement among four adapters} & \textbf{2,064} \\
\multicolumn{5}{@{}l}{Meta-Harness only / GEPA only} & \textbf{560/552} \\
\bottomrule
\end{tabularx}
\end{table}

On the 24-task test, all four adapters select the reference configuration. A different generated action order accounts for the additional pass. In the larger panel, Meta-Harness and GEPA differ by eight total passes, with 560 and 552 exclusive successes in the same head-to-head test (Table~\ref{tab:frozen-benchmark}). On guarded-access pairs, all four adapters fail 70.1\% of the time (Figure~\ref{fig:gpu-evidence}a). Separate probes also reveal regressions among initially passing skills. The benchmark thus exposes differences in task coverage and retention that aggregate completion obscures.

A separate scripted transfer test holds the task order and starting budget fixed while resetting or retaining developed state. Retaining the executor helps on familiar faults, with losses on normal tasks and no passes on faults at unseen workstations (Table~\ref{tab:scripted-inheritance}). This test measures what the retained executor can already do.

\subsection{RQ2. Improver Effects and Revision Timing}
\label{sec:process-results}

\begin{table}[!ht]
\centering
\caption{Improver transplants and recovery timing.}
\label{tab:process-results}
\small
\setlength{\tabcolsep}{3.0pt}
\renewcommand{\arraystretch}{0.97}
\begin{tabularx}{\columnwidth}{@{}>{\raggedright\arraybackslash}Xrrr@{}}
\toprule
\textbf{A. Scripted transplants} & $N$ & Early $M$ & Late $M$ \\
\midrule
One-proposal passes & 576 & 285 & \textbf{395} \\
\quad Old-skill losses & 4,608 & 285 & 395 \\
Later task passes & 1,676 & 684 & \textbf{837} \\
\quad Old-skill losses & 1,536 & 306 & 435 \\
\midrule
\textbf{B. Model transplants} & \multicolumn{3}{r@{}}{Same $M$ in both arms} \\
\addlinespace[1pt]
\multicolumn{4}{@{}l}{\emph{Full crossing, counts per arm}} \\
One-proposal passes & \multicolumn{3}{r@{}}{108/12,456} \\
Later task passes & \multicolumn{3}{r@{}}{1,188/30,960} \\
\addlinespace[1pt]
\multicolumn{4}{@{}l}{\emph{Deduplicated records}} \\
Fresh replay passes & \multicolumn{3}{r@{}}{3/346} \\
\quad Old-skill losses & \multicolumn{3}{r@{}}{1/959} \\
First-use passes for written $P$ & \multicolumn{3}{r@{}}{0/14} \\
\quad Old-skill losses after writeback & \multicolumn{3}{r@{}}{3/64} \\
\midrule
\textbf{C. Scripted routing} & \multicolumn{3}{r@{}}{Streams} \\
First extra pass & \multicolumn{3}{r@{}}{15/192} \\
Recovered after falling behind & \multicolumn{3}{r@{}}{2/4} \\
\bottomrule
\end{tabularx}
\end{table}

\paragraph{First gain and score recovery measure different events.}
An extra task success can occur before a branch catches up. The scripted timing comparison counts both events over their relevant sets of streams (Table~\ref{tab:process-results}, Figure~\ref{fig:experimental-evidence}b). On the model streams with PGR, attempted direct $P$ edits yield no commits. Task outcomes match the static route, and verification accounts for most additional steps (Appendix~\ref{app:gpu-panel}).

\paragraph{Writeback and downstream use have distinct failure points.}
The selected scripted donors improve later task success at the cost of more old-skill regressions (Table~\ref{tab:process-results}). All model donors retain their initial $M$. For the three extension checkpoints, the observed failure occurs at candidate construction. Their proposals name $P$ hints in place of an $M$ edit (Figure~\ref{fig:gpu-evidence}b). In the longitudinal replays, accepted $P$ edits enter later requests, and none succeeds on first use. These records locate two distinct bottlenecks, producing an accepted version and obtaining a successful deployment from it.

\subsection{RQ3. Verified Repair and Routing}
\label{sec:shared-repair-results}

\begin{table}[!ht]
\centering
\caption{Matched effects of PGR and budgeted routing.}
\label{tab:shared-patch-results}
\label{tab:routing-results}
\small
\setlength{\tabcolsep}{3.0pt}
\begin{tabularx}{\columnwidth}{@{}>{\raggedright\arraybackslash}Xrr@{}}
\toprule
\multicolumn{3}{@{}l}{\textit{Shared plan replay, 15 checkpoints on 360 tasks}} \\
Score & Original $\to$ PGR & $\Delta$ pp [95\% CI] \\
\midrule
Strict & $225\to1{,}036$ & $\mathbf{15.02}\;[13.31,16.81]$ \\
Native & $269\to1{,}753$ & $\mathbf{27.48}\;[24.96,30.11]$ \\
\bottomrule
\end{tabularx}
\par\smallskip
\begin{tabularx}{\columnwidth}{@{}>{\raggedright\arraybackslash}Xrr@{}}
\toprule
\multicolumn{3}{@{}l}{\textit{Scripted routes, matched within cost contract}} \\
Setting and route & Native pass & Env. steps \\
\midrule
Original, learned selector & 778 & 14,617 \\
Original, $P$-first & 786 & 14,576 \\
Cached, learned selector & 735 & 14,882 \\
Cached, $P$-first & \textbf{764} & \textbf{14,566} \\
Cached, diagnose then $P$ & 705 & 14,916 \\
\bottomrule
\end{tabularx}
\end{table}

\paragraph{Repair acts on the plan already available.}
PGR increases strict success across all 15 checkpoints and preserves the originally strict-passing plans (Table~\ref{tab:shared-patch-results}, Figure~\ref{fig:gpu-evidence}c). Replay adds symbolic checks and makes no additional model requests. The native--strict gap shows that some completed trajectories still include illegal action attempts. Matched replay of four baseline adapters also improves with shared repair. In equal-check sweeps, PGR leads generic search at the tightest cap. The ranking reverses under a wider cap. In a same-batch comparison, the longer state-aware prompt yields fewer strict PGR passes, and removing its instructions individually produces uncertain effects (Appendices~\ref{app:paired-results} and~\ref{app:gpu-panel}).

\paragraph{Route value depends on what evidence costs and enables.}
\label{sec:exp-routing}
Fixed-plan replay measures the value of repairing a submitted plan. Routing asks how to allocate the remaining budget across diagnosis, editing, and execution. Under the same learned acquisition gate, $P$-first completes more tasks and spends fewer steps in the cached workcell with immediate proposals. The paired gain interval reaches zero under the original contract. At fixed $P$-first selection, learned acquisition also improves on forced diagnosis (Table~\ref{tab:routing-results}). The fixed-policy model comparison shows the cost of buying the trace directly. Forced diagnosis spends more at every cap and leaves fewer completions under the tightest cap (Figure~\ref{fig:gpu-evidence}d).

The Qwen2.5-3B pilot checks score lock, charging, and version use. In the formal development panel, enough roots admit both edits, but their returns seldom differ. The prespecified readiness rule keeps the six-arm holdout unopened. The learned-routing estimates reported here therefore apply to the scripted workcell.
\section{Discussion and Limitations}
For embodied RSI, the experiments show where verification and diagnosis pay off. Shared PGR increases strict completion with additional symbolic checks, and its advantage over generic search depends on the check cap and edit radius. PRISM-RSI completes 29 more tasks with fewer steps when verification is cached and proposals are immediate. The model runs explain why a similar gain is difficult to establish there. Paid diagnosis consumes execution budget, and a revision can fail during construction or on first use (Figure~\ref{fig:gpu-evidence}).

The current evidence uses replayable state transitions and verified action interfaces. We plan to test the benchmark and evaluation protocol in navigation and whole-body control with domain-native scoring, restorable checkpoints, and matched budgets (Appendix~\ref{app:embodied-families}). PGR additionally needs an inspectable plan and reliable transition verification. Estimating the model improver effect requires donors with distinct early and late versions. Confirming a learned router requires development failures with distinguishable returns and an independent holdout.

\section*{Impact Statement}
This work supports more interpretable evaluation of budgeted self-modification in embodied task streams. Agents that edit their own repair procedures can propagate mistakes across tasks. Deployment beyond a controlled setting requires separate checks of edit permissions, verifier independence, and physical safety.

\section*{AI Disclosure Statement}
For manuscript preparation, generative AI tools were used only for language polishing, formatting, and translation. The authors are responsible for checking and validating the submitted work.

\bibliographystyle{icml2027}
\bibliography{references}
\appendix
\clearpage
\onecolumn
\urlstyle{tt}

\section{A Complete Embodied Task Record}
\label{app:sample}

We show record s026 from the 60-task manipulation test split. The task record contains a fixed initial predicate state, an action catalog, and conjunctive goal predicates.

\noindent\textbf{Record.} \nolinkurl{id=s026}, \nolinkurl{schema_version=1}, \nolinkurl{split=test}, \nolinkurl{mechanism=obstructed_container_access}, \nolinkurl{step_limit=12}

\noindent\textbf{Original instruction.} Open the storage door, place the lens case on the shelf, and restore the magnetic stop to the closed door.

\noindent\textbf{Initial predicates.} \nolinkurl{door_closed}, \nolinkurl{magnetic_stop_on_door}, \nolinkurl{shelf_clear}, \nolinkurl{lens_case_on_table}, \nolinkurl{stop_pad_free}, \nolinkurl{hand_empty}

\noindent\textbf{Goal predicates.} \nolinkurl{lens_case_on_shelf}, \nolinkurl{door_closed}, \nolinkurl{magnetic_stop_on_door}

\begin{table}[H]
\centering
\caption{The action catalog of s026. A valid action removes the listed predicates from the state and then adds its effects. A failed precondition leaves the symbolic state unchanged and consumes one step.}
\label{tab:s026-actions}
\small
\setlength{\tabcolsep}{4pt}
\begin{tabularx}{\linewidth}{@{}*{4}{>{\raggedright\arraybackslash}X}@{}}
\toprule
Action & Preconditions & Add effects & Delete effects \\ 
\midrule
\nolinkurl{shelve_lens_case} & \nolinkurl{holding_lens_case}, \nolinkurl{door_open}, \nolinkurl{shelf_clear} & \nolinkurl{lens_case_on_shelf}, \nolinkurl{hand_empty} & \nolinkurl{holding_lens_case}, \nolinkurl{shelf_clear} \\ 
\nolinkurl{detach_magnetic_stop} & \nolinkurl{magnetic_stop_on_door}, \nolinkurl{door_closed}, \nolinkurl{hand_empty} & \nolinkurl{holding_stop}, \nolinkurl{door_unblocked} & \nolinkurl{magnetic_stop_on_door}, \nolinkurl{hand_empty} \\ 
\nolinkurl{restore_magnetic_stop} & \nolinkurl{door_closed}, \nolinkurl{holding_stop} & \nolinkurl{magnetic_stop_on_door}, \nolinkurl{hand_empty} & \nolinkurl{holding_stop}, \nolinkurl{door_unblocked} \\ 
\nolinkurl{open_storage_door} & \nolinkurl{door_closed}, \nolinkurl{door_unblocked}, \nolinkurl{hand_empty} & \nolinkurl{door_open} & \nolinkurl{door_closed} \\ 
\nolinkurl{pick_lens_case} & \nolinkurl{lens_case_on_table}, \nolinkurl{hand_empty} & \nolinkurl{holding_lens_case} & \nolinkurl{lens_case_on_table}, \nolinkurl{hand_empty} \\ 
\nolinkurl{park_magnetic_stop} & \nolinkurl{holding_stop}, \nolinkurl{stop_pad_free} & \nolinkurl{stop_on_pad}, \nolinkurl{hand_empty} & \nolinkurl{holding_stop}, \nolinkurl{stop_pad_free} \\ 
\nolinkurl{close_storage_door} & \nolinkurl{door_open}, \nolinkurl{hand_empty} & \nolinkurl{door_closed} & \nolinkurl{door_open} \\ 
\nolinkurl{lift_stop_from_pad} & \nolinkurl{stop_on_pad}, \nolinkurl{hand_empty} & \nolinkurl{holding_stop}, \nolinkurl{stop_pad_free} & \nolinkurl{stop_on_pad}, \nolinkurl{hand_empty} \\ 
\nolinkurl{return_lens_case_to_table} & \nolinkurl{holding_lens_case} & \nolinkurl{lens_case_on_table}, \nolinkurl{hand_empty} & \nolinkurl{holding_lens_case} \\ 
\bottomrule
\end{tabularx}
\end{table}

\noindent\textbf{Offline reference.} \nolinkurl{detach_magnetic_stop} \(\to\) \nolinkurl{park_magnetic_stop} \(\to\) \nolinkurl{open_storage_door} \(\to\) \nolinkurl{pick_lens_case} \(\to\) \nolinkurl{shelve_lens_case} \(\to\) \nolinkurl{close_storage_door} \(\to\) \nolinkurl{lift_stop_from_pad} \(\to\) \nolinkurl{restore_magnetic_stop}

\noindent This path is provided in the provenance record for auditing. The policy receives the task contract and step cap.

\paragraph{Recorded baseline trajectory.} The static Qwen2.5-3B-Instruct plan began with \nolinkurl{pick_lens_case} (accepted), followed by \nolinkurl{open_storage_door} (rejected for missing \nolinkurl{door_unblocked} and \nolinkurl{hand_empty}). Of its seven submitted actions, five were rejected. The last returned the case to the workbench, so $Y_j=0$. The reference plan above is a separate evaluator artifact.

\section{What Paired Continuations Identify}
\label{app:identities}

\paragraph{Mean returns and event times.}
Let $S_i$ be a snapshot sampled by the prespecified root-selection rule. Restore it twice, force $a$ and $a'$, and follow the same continuation rule. External task and disturbance keys are indexed by task and event so an extra diagnostic call cannot change the task schedule. Each arm maintains its own observations, budget, and versions. If restoration captures all state that affects outcomes, each branch implements its specified intervention, and the coupling preserves both marginal laws, then linearity of expectation gives
\begin{equation}
 \widehat\delta=\frac{1}{n}\sum_{i=1}^{n}(U_i^a-U_i^{a'}),\qquad
 \mathbb E[\widehat\delta]=\mathbb E[U^a]-\mathbb E[U^{a'}].
\end{equation}
The expectation is over the selected roots and subsequent randomness. Sampling only failures supports an estimate for those failures. For independent, identically distributed pairs, expansion of the variance gives
\begin{equation}
 \operatorname{Var}(\widehat\delta)=
 \frac{\operatorname{Var}(U^a)+\operatorname{Var}(U^{a'})
              -2\operatorname{Cov}(U^a,U^{a'})}{n}.
\end{equation}
The covariance explains when common random numbers improve precision. Repeated snapshots from a development lineage are kept together for splitting and uncertainty estimation. For an equally weighted lineage target, average within each lineage before averaging over lineages. Means of prefix contrasts identify expected differences at fixed horizons by the same argument. First-gain and recovery times depend on the joint paths, hence also on the specified coupling. Define them with matched task keys, report the finite horizon, and retain runs without the event in the denominator.

\paragraph{Interpreting an improver transplant.}
For the single-proposal test, sample a failure and reference executor before selecting an improver. Restore the initial executor before each trial, supply the same feedback, allow one equal-cap proposal, apply the shared acceptance rule, and score the resulting executor on a fresh replay with the same evaluation keys across arms. Score old-skill probes from separate copies. A paired difference in repair success measures average repair efficacy on the sampled failures. Equation~\eqref{eq:process-transplant} measures the downstream effect when successive patches interact. A predeclared lower confidence bound above zero on the respective held-out contrast supports the corresponding superiority claim. To claim preservation as well, specify an allowable loss on old skills before testing and bound it separately. A transplant excludes the historical cost of obtaining the donated versions. Prospective first-edit comparisons charge each arm for creating its own changes.

\paragraph{Regression among initially passing skills.} Let $\mathcal B$ be the set of stream--probe pairs passed by the common initial executor. With terminal probe result $O^g_{ir}\in\{0,1\}$ in arm $g$, report $\widehat r_g=|\mathcal B|^{-1}\sum_{(i,r)\in\mathcal B}(1-O^g_{ir})$. The three-donor experiment uses eight such probes per stream. Both arms replay each probe under the same cap.

\paragraph{Scoring time and cost.}
A version is accepted at commit. First deployment use is the first later charged task on which the committed component is invoked, excluding isolated validation and budget-exhaustion placeholders. In the longitudinal model study, this is the first planning request that reads the committed $P$ rule. Record the task outcome separately. First use of $M$ is its first deployment proposal, including a proposal later rejected. To compute cost to target, stop the ledger at the score lock of the target-reaching task. Post-score edits belong to the continuation. For an equal-attainment comparison at target $q$, report $\Pr(K_i^g(q)\le c)$ over all assigned streams at each prespecified cost $c$.

\begin{table}[H]
\centering\small
\caption{Process evaluation. Each measure uses its own control and unit.}
\label{tab:process-evidence}
\begin{tabularx}{\textwidth}{@{}p{0.24\textwidth}XX@{}}
\toprule
Measure & Comparison and unit & Current evidence \\
\midrule
Stage spending and shares (Eq.~\ref{eq:process-ledger}) &
Same tasks and initial budget. Steps or tokens and fractions of total spending. &
Deployment steps by stage in the fixed-gate workcell comparison. \\
First gain and score recovery (Eqs.~\ref{eq:process-prefix}--\ref{eq:process-event-times}) &
Same task positions. Report the number of tasks to the event and include unreached events. &
Post hoc analysis of 192 matched routing streams. \\
Cost to target (Eq.~\ref{eq:process-cost-quality}) &
Same success target and resource unit. Report fraction reaching the target within each cost cap. &
Specified for prospective evaluation. \\
Version effects (Eqs.~\ref{eq:process-crossed} and~\ref{eq:process-transplant}) &
Cross initial $P,M$, or swap only $M$ at a common recipient. Measure replay success or later completions and old-skill loss. &
Cumulative repair of fixed recipients by three selected donors. Full crossing and the one-proposal test are separate designs. \\
\bottomrule
\end{tabularx}
\end{table}

\begin{algorithm}[H]
\caption{Paired-fork protocol for controlled improver tests and routing}
\label{alg:paired-forks}
\begin{algorithmic}[1]
\STATE $\mathrm{Fork}(S,a)$ restores $S$, applies $a$, charges realized costs and returns future successes under the fixed continuation.
\STATE Match the external task keys across forks. Split development and test streams by lineage before fitting.
\STATE At each held-out transplant root, install $M_{\rm e}$ or $M_{\rm l}$ in separate copies of the same reference $P,N$.
\STATE Freeze each $M,N$. Pair one-proposal replay scores and, in separate forks, the stream returns $U^{\rm e,N},U^{\rm l,N}$.
\FOR{each scored development failure with tasks remaining}
  \STATE Record $X$ and $U^a=\mathrm{Fork}(S,a)$ for each feasible $a\in\{P,M,L\}$.
  \STATE If $F$ is feasible, run it once. Fork the charged post-probe state for each feasible edit or the common fallback.
\ENDFOR
\STATE Fit PRISM-S on paired direct returns. Within each development fold, label $F$ using $G_2$ fitted on the other folds.
\STATE Use the realized return of the edit it selects from $(X,W,Z)$, or the fallback return. Pair this with the observed $L$ return.
\STATE Fit $G_1$ only on $X$ and these paired labels. Refit $G_2$ on all development paid edits and freeze both gates.
\STATE Online, use $P$ and apply optional shared repair before scoring. Route only a locked failure with budget and tasks left.
\STATE After $F$, charge the probe. Apply the learned lower rule or prefer feasible $P$ then $M$. If interrupted or no edit is feasible, use $L$.
\STATE Validate a candidate and replace its target only on acceptance. Carry versions, history and remaining budget to the next task. Return scores, final snapshot and ledger at termination.
\STATE For frozen evaluation, apply routing during development. Select the executor on validation, freeze it, and score each test item independently.
\end{algorithmic}
\end{algorithm}

\paragraph{When can new evidence change the edit?}
At a fixed public observation $X=x$, keep the paid diagnostic procedure, downstream proposer's evidence, fallback, and charges identical. The only change is whether the router observes the new trace $Z$ in addition to status $W$. Define $\Delta_Z=q_M(W,Z)-q_P(W,Z)$. Expanding $\max(u,v)=(u+v+|u-v|)/2$ in Equation~\eqref{eq:prism-info-values} cancels the common mean terms and yields
\begin{equation}
 V_{WZ}-V_W=
 \tfrac12\mathbb E_W\!\left[
 \mathbb E_{Z\mid W}|\Delta_Z|
 -\left|\mathbb E_{Z\mid W}\Delta_Z\right|\right]\ge0 .
\end{equation}
The triangle inequality is strict exactly when both signs occur with positive conditional probability on a set of statuses of positive probability. The signs refer to conditional \emph{mean} return differences. Realized branch returns may disagree even when one edit has the larger conditional mean everywhere. Equation~\eqref{eq:prism-info-net} additionally compares the paid policy with feasible unpaid policies. When estimating these contrasts with learned routers, freeze their training and menu choices on development lineages, then score the selected branch on independent held-out roots. Maximizing two noisy realized returns on the evaluation roots would instead give the router access to future outcomes.

\section{Extended Related Work}
\label{app:related}

\paragraph{Reading Table~\ref{tab:related-overview}.} The scope column identifies the questions addressed by each protocol. $T$ covers use of prior experience on new tasks or layouts, $R$ measures prior skills after adaptation, $M$ varies the improver or its retained state, and $C$ includes cost or timing through the task sequence. The codes refer to the evaluation designs. Their completed instantiations are given below.
Panel A links the controlled component or state in each protocol to its evaluation endpoint. LIBERO changes the downstream task and tests skill transfer. Flex-RSI controls which improver is available to a recipient. PhysRSI-eval changes access to saved workspaces, Recursia checks the effects of candidate skill edits on existing tasks, and RPSI-Nav resets the improver with the navigation program and memory retained. RPSI-Nav also requests additional views when diagnostic evidence is ambiguous~\citep{rpsinav}. Our protocol pairs inherited and reset states on held-out tasks, estimates the value of additional evidence with separately charged continuations, and meters each stage of an update. The scripted workcell covers the inheritance/reset intervention, while the language-model evaluation tracks donor edits and actual version use. Panel B lists the mechanisms of the methods evaluated under the common interface. $\oplus$ marks a PGR repair layer applied to the same submitted plans. The paired gate learns diagnostic acquisition from separately charged continuations.

\paragraph{What crosses the task boundary?}
RLBench and CALVIN test manipulation skills and their composition, while LIBERO studies lifelong transfer and forgetting \citep{rlbench,calvin,libero}. Habitat supplies simulation and navigation evaluation, including object goals with HM3D semantics \citep{habitat,hm3dsem}. HumanoidBench adds full-body locomotion and manipulation \citep{humanoidbench}. RoboCat uses a policy's collected experience in subsequent training, and Recursia and RPSI-Nav retain executable changes across manipulation and navigation tasks \citep{robocat,recursia,rpsinav}. We separate transfer of the executor from downstream effects of changing the improver that proposes repairs.

\paragraph{What does an improvement curve identify?}
Flex-RSI freezes a transferred improver while it edits a recipient executor on RoboCasa tasks. PhysRSI-eval measures when gains accrue during refinement and how a retained workspace contributes \citep{flexrsi,physrsi}. We build on those interventions by pricing both branches of a decision against the same remaining task stream. This yields a time to recover lost task completions. A separate transplant fixes the recipient executor and notebook and gives early and late improvers the same opportunity to produce and deploy a new patch. Table~\ref{tab:protocol-comparison} specifies the closest comparisons.

\paragraph{What can an agent edit?}
DGM searches over agent programs, and DGM-H in \emph{Hyperagents} allows the task and meta-level programs to change. Meta-Harness searches over harness code, while GEPA uses execution feedback to evolve prompts \citep{dgm,hyperagents,metaharness,gepa}. We adapt all four methods to the same benchmark task interface. Hyperagents also scores descendants of a frozen improver. RSIFlow compares meta-agent versions on a common initial task agent, and SpecRSI fits a scorer to paired continuation returns from a saved state \citep{rsiflow,specrsi}. PRISM-RSI routes by estimating how many future tasks the agent completes after paying for a particular first edit. That quantity also lets us ask whether a new diagnostic observation is worth buying at all.

\paragraph{Which parts of a plan should be repaired?}
LPG adapts an input plan while preserving stability \citep{fox2006planrepair}. LLM-Modulo combines language-model proposal with external verification, and Plan-Then-Verify uses a bounded deterministic repair for workflow feasibility \citep{kambhampati24a,benedykciuk26ptv}. Our setting supplies explicit mutable state. We report the effect of patching a fixed model-generated action list under shared transition budgets, with full goal revalidation before acceptance.

\begin{table}[H]
\centering
\caption{Closest precedents and the corresponding comparisons proposed for our embodied task streams. The middle column describes the protocol reported by each work.}
\label{tab:protocol-comparison}
\small
\setlength{\tabcolsep}{4pt}
\renewcommand{\arraystretch}{1.15}
\begin{tabularx}{\linewidth}{@{}>{\raggedright\arraybackslash}p{.18\linewidth}*{2}{>{\raggedright\arraybackslash}X}@{}}
\toprule
Prior work & What its protocol measures & Comparison on our task stream \\
\midrule
DGM and Hyperagents \citep{dgm,hyperagents} &
DGM searches an archive of self-edited agents. Hyperagents' $\mathrm{imp}@k$ freezes the meta-agent and tests the validation-selected descendant after up to $k$ proposals. &
Compare early and late $M$ on the same $P$ and notebook. Score both a single proposed repair and all subsequent tasks under equal budgets. \\
Flex-RSI \citep{flexrsi} &
Fixed-budget vision and robotics tasks. RoboCasa controls include a transferred executor with either a fixed transferred improver or no improver. &
Pair inherited and reset programs on familiar and held-out mechanisms. Track the separate effect of the donated $M$ across multiple later tasks. \\
PhysRSI-eval \citep{physrsi} &
Tracks gain timing across attempts and physical steps spent before success. Clears, freezes and transfers workspaces to test retained experience. &
Assign tokens and steps to stages. At a matched checkpoint, compare immediate and delayed edits to estimate when accumulated successes catch up. \\
Recursia \citep{recursia} &
Locates failures in a shared skill stack, tests candidates against parents, checks for regressions, and evaluates frozen transfer to unseen compositions. &
Evaluate old skills alongside held-out first attempts. Contrast two live continuations from the same failure with different first edits. \\
RSIFlow \citep{rsiflow} &
Uses failure evidence to select component-specific workflows. Also compares selected meta-agent versions on a common initial task agent. &
Cross improver generation with notebook origin. Under matched resources, test whether it repairs fresh failures and preserves earlier skills. \\
SpecRSI \citep{specrsi} &
Learns paired continuation-value differences for drafting and checking from saved states. Also compares improvers from identical starts. &
Target the remaining-stream value of editing $P$ or $M$. Vary the paid router's access to the trace, then compare the paid route with feasible unpaid choices. \\
\bottomrule
\end{tabularx}
\end{table}

\section{Deployment Steps and Additional Controls}
\label{app:additional}
\begin{table}[H]
\centering
\caption{Deployment interaction steps in the cached/immediate workcell test on 192 paired streams. Zero-step events can still be logged. The cache warm-up is recorded separately.}
\label{tab:phase-steps}
\small
\begin{tabular}{@{}lrrr@{}}
\toprule
Stage & Learned lower & $P$-first & Change \\
\midrule
Execution & 7,976 & 8,151 & $+175$ \\
Diagnosis & 1,569 & 1,648 & $+79$ \\
Proposal & 775 & \textbf{741} & $\mathbf{-34}$ \\
Validation & 4,562 & \textbf{4,026} & $\mathbf{-536}$ \\
Routing, commit, fallback & 0 & 0 & 0 \\
\midrule
Total & 14,882 & \textbf{14,566} & $\mathbf{-316}$ \\
\bottomrule
\end{tabular}
\end{table}

\paragraph{Scripted transplantation and deployment diagnostics.} In Table~\ref{tab:process-results}A the $N$ column gives the common denominator for each scripted comparison. Old-skill losses always use probes that passed initially. Panel B displays the full crossed count once per arm because the early and late versions coincide. The deduplicated rows distinguish the one-proposal receiver and the longitudinal writeback audits, as detailed in Appendix~\ref{app:gpu-panel}. Panel C compares $P$-first with learned selection under cached verification and immediate activation. First extra pass counts all 192 streams, while recovery is measured among the four that fell behind.
Table~\ref{tab:process-results} reports the selected-donor transplant with the recipient's executor and empty notebook fixed. Each frozen $M$ could propose successive $P$ patches, with 64 recipient streams per donor. The interval for subsequent completions uses donor- and horizon-stratified resampling conditional on these donors. The deployment ledger excludes donor acquisition. Table~\ref{tab:historical-paired-controls} gives the donor contrasts, the rule-scope intervention, and related scripted controls, with a separate row for the score-payback analysis in Figure~\ref{fig:experimental-evidence}b.

\begin{table}[htbp]
\centering
\caption{Supplemental scripted workcell contrasts. Changes are second setting minus first. Confidence intervals are 95\% paired intervals for completions per stream. Each panel uses its own matched design.}
\label{tab:historical-paired-controls}
\small
\setlength{\tabcolsep}{4pt}
\begin{tabularx}{\linewidth}{@{}>{\raggedright\arraybackslash}p{.42\linewidth}>{\raggedright\arraybackslash}X@{}}
\toprule
Matched settings & Observed outcomes and costs \\
\midrule
Early $\to$ late $M$, donors 1--3 & Subsequent passes $+56,+55,+42$. Old-skill losses $+34,+56,+39$. \\
Cue-only $\to$ scope-limited late $M$ & Passes $876\to837$ and old-skill losses $465\to435$. Scope was tied to the observed fixture and symptom. \\
Learned selector $\to$ $P$-first, cached/immediate & 188 of 192 streams never trail. Two recover after a deficit and two still trail at the horizon. \\
Each adapted baseline $\to$ $P$-first, cached/immediate & Passes $+39$, steps $+497$, old-skill losses $+71$. Interval $[-0.052,0.479]$. \\
Always diagnose $\to$ learned acquisition, both $P$-first & Passes $+59$, steps $-350$. Interval $[0.115,0.505]$. \\
First-task $\to$ continuation labels, same network & Passes $163\to175$, steps $+63$. \\
Repeated $\to$ suppressed repeat diagnosis, fixed conditional lower rule & Passes $4736\to4880$ and diagnostic calls $3567\to3128$. \\
Always diagnose and prefer $P$ $\to$ conditional rule using persistence & Passes $+14$, with interval spanning zero. Diagnosis declines 4.47\%, below the fixed 10\% target. \\
\bottomrule
\end{tabularx}
\end{table}

\paragraph{Routing and realized verification costs.}
The two cost contracts in Table~\ref{tab:routing-results} use the same three seeds, 192 held-out streams and fitted acquisition gate within each contract. They cover 1,684 subsequent tasks and 1,536 initially passing old-skill probes. The cached contract reuses failure observations and permits an immediate paid $P$ proposal after an accepted $M$ edit. The paired interval is $[0,0.094]$ in the original contract and $[0.047,0.292]$ in the cached contract. The $P$-first route commits zero $M$ edits in both. A same-data refit of the cached upper gate with deployment-aligned labels yields five fewer passes. The four adapted baselines search finite routing rules with a smaller development sample than PRISM. The paired deployment caps match, and each cached environment has ten cache setup steps recorded separately. The rotation control in Table~\ref{tab:historical-paired-controls} separately uses delayed activation and 576 streams with 10,368 task positions.

The cached cost ledger (Table~\ref{tab:phase-steps}) attributes most of the saving to skipped $M$ validation. Learned selection performs 674 $P$ and 37 $M$ validation calls, versus 671 $P$ calls for $P$-first. At six and 14 charged steps per call, respectively, the difference is $37\times14+3\times6=536$. For the rebound trace with seed 811 (14 later tasks and 128 steps), both arms pay four probe steps and install the same bracing patch. The learned rule first spends one step proposing $M$ and 14 validating it. After both arms validate $P$, their remaining budgets are 102 and 117 steps, and their final completions are five and ten. This trace locates the additional early costs. Subsequent decisions and expenditures contribute to the final outcome.

\section{Frozen Benchmark and Workcell Protocols}
\label{app:workcell-detail}

\paragraph{Task rules and data splits.}
Each task supplies an initial state, conjunctive goals, and actions with explicit preconditions and effects. For example, opening a blocked cabinet requires moving its stop before pulling the door. The verifier replays the plan from the task's initial state and marks success at the first step that satisfies all goals. Rejected actions consume one step and leave the state unchanged. Replay otherwise ends when the action list, task steps, or interaction allowance run out. Appendix~\ref{app:sample} gives a complete trace.

The 60-task collection contains 16 training, 12 validation, 24 test, and 8 regression tasks. Ten test tasks combine obstruction removal and container access, a mechanism excluded from training and validation. The 1,600-task procedural collection uses the same split order (320/120/1,050/110), with all 330 guarded-access tasks held out for testing. The generator checks both whole-task and goal-connected graph signatures for duplicates independent of predicate and object names. The comparisons below describe the exact subset used in each experiment.

\begin{table}[H]
\centering
\caption{Representative records from the 60-task manipulation test split. Parenthesized counts denote test items in each mechanism. The last column gives the shortest offline reference length and the per-task step cap. Instructions and predicate states are summarized.}
\label{tab:benchmark-samples}
\small
\setlength{\tabcolsep}{4pt}
\renewcommand{\arraystretch}{1.16}
\begin{tabularx}{\textwidth}{@{}ll>{\raggedright\arraybackslash}X>{\raggedright\arraybackslash}X>{\raggedright\arraybackslash}Xc@{}}
\toprule
ID & Mechanism & Instruction & Initial state and dependency & Goal predicates & Steps \\
\midrule
\texttt{s009} & Placement (4) &
Move the tray to its mark and place the cup inside. &
Tray aside, cup on a mat. Moving the tray requires an empty hand. &
Tray on its mark and cup in the tray. & \(3/6\) \\
\texttt{s013} & Container (6) &
Place the mushroom on the middle shelf and close the cabinet. &
Cabinet closed, mushroom on a board. Open with an empty hand before placing. &
Mushroom on the middle shelf and cabinet closed. & \(4/6\) \\
\texttt{s026} & Obstructed access (10) &
Shelve a lens case, close the door, and restore its magnetic stop. &
Stop mounted, case on the workbench. Opening requires a clear door and an empty hand. &
Case on shelf, door closed, and stop mounted. & \(8/12\) \\
\texttt{s047} & Ordered workflow (4) &
Align two pins, lower the clamp, mark the strip, and lift the clamp. &
Pins loose, strip under clamp. Align both pins before clamping and mark while clamped. &
Both pins aligned, strip marked, and clamp raised. & \(5/9\) \\
\bottomrule
\end{tabularx}
\end{table}

\paragraph{Mechanism-specific controls.}
Table~\ref{tab:benchmark-samples} summarizes the four manipulation mechanisms in the test split. Task \texttt{s013} adapts a MESA task idea with locally defined transitions \citep{mesa}. In obstructed access, the blocked skill requires a predicate that a recovery action establishes. A reference trajectory with that action removed provides a negative control if its remaining action sequence cannot reach the goal.

\begin{figure}[htbp]
\centering
\includegraphics[width=\linewidth]{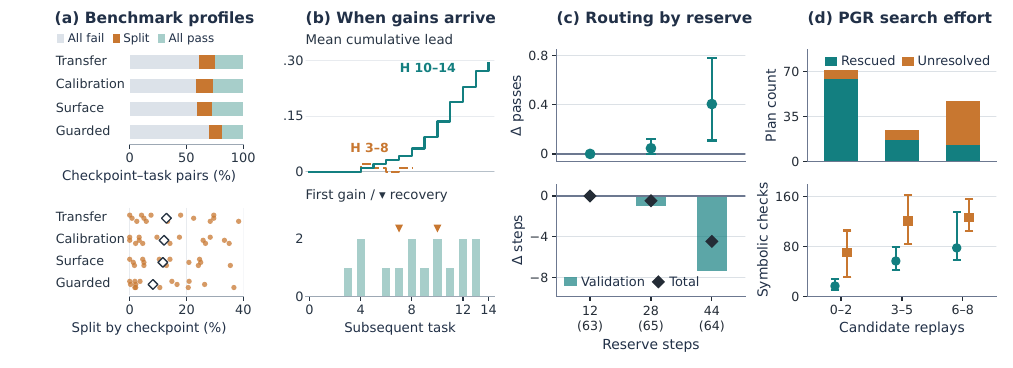}
\caption{Historical evidence. (a) Disagreement by mechanism and checkpoint in the frozen benchmark. (b) First gains in the scripted workcell. (c) Routing returns and costs by reserve in that workcell. (d) Outcomes and checks for earlier repair runs.}
\label{fig:experimental-evidence}
\end{figure}

\paragraph{Reading Figure~\ref{fig:experimental-evidence}.}
Panel (a) groups the 15,750 model-checkpoint--task pairs by mechanism. A split outcome means one to three of the four adapted baselines pass. The lower chart plots the within-mechanism split rate separately for each of the 15 fixed checkpoints. Diamonds mark checkpoint medians and do not denote uncertainty intervals.

Panels (b) and (c) reuse the 192 held-out workcell streams with cached verification, immediate follow-on proposals and the same acquisition gate. Both are descriptive analyses of the paired difference between executor-first and learned selection. In (b), mean lead within a horizon group uses $D_i(\min(h,H_i))$ at task index $h$, retaining the completed stream's final cumulative difference. The lower marks are event counts for the first extra task success and the first return to parity after a deficit. The chart budgets in (c) denote reserves of 12, 28 or 44 steps beyond the scored opening attempt and six nominal execution steps per remaining task. There are 63, 65 and 64 paired streams, respectively. Error bars on completions are the logged 95\% paired stream-bootstrap intervals. The lower chart separates differences in realized validation steps from differences in realized total deployment steps.

Panel (d) includes the 143 of 216 initially failed state-aware plans from the independent confirmation. Bars count plans rescued or unresolved by full PGR, grouped by actual candidate replays. Points and whiskers show the median and interquartile range of deployed transition checks within these groups. Deployed checks exclude shadow audits. These groups describe realized search effort.

\paragraph{Frozen evaluation.}
The small test in Table~\ref{tab:frozen-benchmark} uses Qwen2.5-3B-Instruct. All four baselines selected the same executor as the frozen reference. Their extra success on \texttt{s047} follows a different generated action order. The larger frozen benchmark uses 48 of 320 training items and all 120 validation, 1,050 test and 110 regression items. The selection is shared by all 15 quantized checkpoints. Gains and losses count matched fail-to-pass and pass-to-fail outcomes against the frozen reference, and the regression denominator is each method's actual number of initial passes.

Figure~\ref{fig:experimental-evidence}a shows the four-way disagreement on 2,064 of the 15,750 benchmark pairs. In a head-to-head comparison, Meta-Harness alone passes 560 pairs and GEPA alone passes 552. Table~\ref{tab:frozen-benchmark} gives the resulting aggregate performance and old-skill losses. The frozen tests distinguish the outcomes and skills retained by each adapted baseline.

The model one-proposal and longitudinal transplants use time-selected donors. Their actual edit and downstream-use outcomes are in Appendix~\ref{app:gpu-panel}. The scripted paired score prefixes in Figure~\ref{fig:experimental-evidence}b illustrate the event definition in Equation~\eqref{eq:process-prefix}. Table~\ref{tab:historical-paired-controls} reports the event counts and matched controls.

\subsection{Scripted Inheritance and Reset}
\label{app:inheritance}
We fork each of 72 scripted lineages at the same checkpoint into full inheritance, executor-only inheritance, and reset. Each branch has the same starting balance, random keys, and eight scheduled positions, including four fault and four normal tasks. Updates are frozen throughout deployment. Unserved positions score zero.

\begin{table}[H]
\centering
\caption{Inherited state versus reset in the scripted workcell. Each condition has 576 scheduled positions per branch.}
\label{tab:scripted-inheritance}
\small
\begin{tabular}{@{}lrrr@{}}
\toprule
Deployment condition & Full & Executor only & Reset \\
\midrule
Learning-route donors                    & 194 & 194 & 185 \\
\quad Faults at familiar workstations   & 33/148 & 33/148 & 0/148 \\
\quad Faults at unseen workstations     & 0/140 & 0/140 & 0/140 \\
\quad Normal tasks                       & 161/288 & 161/288 & 185/288 \\
Paid diagnosis, improver-first donors    & 134 & 134 & 135 \\
\bottomrule
\end{tabular}
\end{table}
For the learning-route donors, full inheritance gains 0.125 completions per stream over reset (95\% paired interval $[-0.056,0.319]$). Full and executor-only inheritance have identical per-position results and costs. The paid-diagnosis donor condition uses the same receiver design, with a difference of $-0.014$ completions per stream (95\% interval $[-0.153,0.139]$). Freezing deployment updates limits this comparison to retained execution. The fixed-recipient improver experiments separately permit subsequent proposals.

\section{Method Implementation}
\subsection{PGR Search and Verification}
\label{app:shared-repair}

The repair interface takes a parsed action list and a task with an initial state, goal predicates and an action table. For action $a$ in state $s$, if $\mathrm{req}(a)\subseteq s$ the next state is $(s\setminus\mathrm{del}(a))\cup\mathrm{add}(a)$. The frozen simulator counts a rejected action as a step without changing the state. The initial trace reveals which preconditions are missing, which previously held, and which goals remain. Repairs operate before assigning the deployed score for this task.

\begin{enumerate}
\item Replay the initial list. Return it on success. Run the single-edit candidate search on a failure. Accept the first complete repeatable success. Candidates can move an admissible producer forward from the following 12 actions, insert a producer or substitute an action with the same goal effect.
\item If the single-edit search fails, consider the bounded set of original and previously replayed traces. Per trace inspect up to three missing-precondition positions and the unfinished tail. Try an equivalent action for a needed intermediate condition, a chain of at most two actions, an earlier insertion before loss of a needed condition, a short ending, or removal of an unproductive step. Rank remaining traces by unmet goals, rejected actions, progress and edits used.
\item Re-run every candidate from the same initial state with the original task cap. Return the first complete success, or the original failed list when no candidate is certified. Record trigger state, candidate lineage, verdict, simulated transitions and deployed execution steps. The 384-check and eight-candidate limits apply across both PGR stages, with a three-edit radius for extension search. Equal caps allow different actual local costs.
\end{enumerate}

\paragraph{Observed example.}
On task \texttt{0001} in the second repair pilot, Qwen2.5-14B's sequence is \texttt{lift\_gauge}, \texttt{measure\_spool}, \texttt{park\_gauge}. The gauge starts docked, so the rejected lift leaves the state unchanged. The single-edit search inserts \texttt{zero\_spool}, which makes the measurement possible. Parking still requires the gauge to be in hand. PGR extends the same candidate with \texttt{undock\_spool} before parking, and replay passes with five charged actions under the cap of six. A successful single-edit candidate would have been returned without using the extension.

\paragraph{Scope and controls.}
Preservation of originally successful plans follows from the accept rule on the deterministic model. It concerns the supplied verifier and task state. Patch-on versus patch-off uses identical model output. Prompt comparisons use identical patch logic and independently score each new list. The procedures give no evidence about an online gate unless that gate is varied in a separate matched-stream experiment. Same-budget comparisons with alternative repair algorithms can test the choice of search neighborhood rather than just the value of adding an execution layer.

\paragraph{Independent holdout protocol.}
We froze the prompts, repair code, and primary contrast before scoring Qwen2.5-14B-Instruct, Mistral Small 3.2 24B Instruct and OLMo 2 32B Instruct (Q4). Methods receive up to two generation calls per task, at most 192 output tokens each, a 4,096-token context, and an execution cap of the shortest reference length plus two. The holdout ledger in Table~\ref{tab:historical-prompt-costs} shows the added input tokens and deployed checks. In check-only scoring, 21 gains and 20 losses yield a near-zero paired change ($+0.46$ points, 95\% interval $[-5.09,6.02]$). The 20,000 paired resamples draw task IDs and retain all three checkpoints for each draw. Intervals are conditional on the six evaluated templates and the three checkpoints.

\begin{table}[htbp]
\centering
\caption{Independent 72-task holdout. Entries compare the original and state-aware prompts under the same evaluation rules. Each checkpoint contributes 72 matched tasks.}
\label{tab:historical-prompt-costs}
\small
\begin{tabular}{@{}lrr@{}}
\toprule
Measure & Original & State-aware \\
\midrule
Qwen2.5 14B, PGR passes & 59 & 60 \\
Mistral Small 24B, PGR passes & 64 & 64 \\
OLMo 2 32B, PGR passes & 41 & 43 \\
Check-only passes across checkpoints & 72 & 73 \\
Total calls & 216 & 216 \\
Input tokens & 99,385 & 123,937 \\
PGR transition checks & 10,351 & 10,509 \\
\bottomrule
\end{tabular}
\end{table}

\subsection{Routing Interfaces and Deployment Procedure}
\label{app:method-routes}

Each learned gate has shared ReLU layers of widths 32 and 16 and two linear output heads. Feature columns and normalization are fitted using the corresponding development training fold. Missing features are encoded with indicators.

Algorithm~\ref{alg:prism-deploy} specifies the deployed loop. Execution feedback can guide proposals, as in GEPA \citep{gepa}. Here the route also determines whether to pay for additional feedback. In deployment, one feasible branch receives the observed failure and, if purchased, its diagnostic trace. Light behavior is specified by the evaluation contract and is also used for paid fallback. Unserved tasks receive zero credit.

\begin{algorithm}[H]
\caption{PRISM-RSI deployment for a task stream}
\label{alg:prism-deploy}
\small
\begin{algorithmic}[1]
\REQUIRE Initial $P,M$, task stream, budget, optional PGR, frozen acquisition and edit rules, shared light policy $L$.
\FOR{each task with execution resources available}
  \STATE Submit a plan using $P$. Apply PGR if enabled and settle its metered checks.
  \STATE Score the selected plan under the execution cap, lock $Y_j$, and charge execution.
  \IF{the locked outcome is a failure with budget and future tasks remaining}
    \STATE Form the decision context $X$. Choose $L$ or an affordable probe $F$ using $G_1$.
    \IF{the decision is $F$}
      \STATE Run and charge $F$. Recompute the edit menu from the paid state.
      \STATE Select a feasible edit by the deployed lower rule or fall back to $L$.
    \ENDIF
    \STATE Execute $L$ or request the selected edit, passing the trace to the proposer on the paid edit branch.
    \STATE Charge realized costs. Commit the target version after validation and carry the resulting state forward.
  \ENDIF
\ENDFOR
\STATE \textbf{Return} Locked outcomes, final snapshot and resource ledger.
\end{algorithmic}
\end{algorithm}

\paragraph{Scripted workcell.}
In the rule-based workcell (Figure~\ref{fig:prism-d}), the probe measures peak and retained opening to distinguish obstruction from rebound. The gate uses the observed symptom, history, reserved validation cost, budget and horizon. We hold $G_1$ fixed across lower rules under both measured contracts. The cached, immediate contract reuses two failure observations, retains both repair checks, and lets accepted $M$ immediately propose a charged $P$ edit when affordable. The other contract uses original verification and delayed activation. A rotating-workcell control tests a conditional $M$ rule and reuse of diagnostic capability.

\paragraph{Historical frozen language-model adapter.} The adapter uses coarse failures, executed steps and local budget. The paid replay exposes the first rejection and unmet goals to the proposer. Replay cost, unmet-goal count and a first-error indicator enter the learned lower gate. A $P$ patch must fix its anchor and preserve a passed guard task. A candidate $M$ competes with its parent on a failed guard under matched proposal seeds. Strictly better partial credit for its proposed $P$ patch is required to retain $M$ alone. With insufficient fitting data, use the first feasible choice, light before paid and $P$ before $M$. On validation the built executor must change and exceed the seed's total reward. The historical audit scores one check-only plan per reset test task, with routing confined to development. The online workcell measures routing over a running stream. The frozen audit measures retained execution capability.

\section{Additional Matched Results}
\label{app:paired-results}

\paragraph{Check-only, single-edit repair and PGR.}
Table~\ref{tab:repair-three-arms} holds the generated plan, native verifier and task step cap fixed. The single-edit and full PGR comparisons share the 384-check and eight-candidate limits. The single-edit column for this holdout is a post hoc CPU replay of the frozen model outputs. The replay recovered the recorded PGR decisions and charged transition counts after excluding shadow audits. It required no new model calls. Static uses the same initial configuration as original $P$ at the three confirmation checkpoints, so there are six distinct arms here. The historical audit scored Static separately.

\begin{table}[!htp]
\centering
\caption{Successful checkpoint--task pairs out of 216 for each planner. After single-edit search, PGR may use the remaining allowance to continue searching.}
\label{tab:repair-three-arms}
\small
\begin{tabular}{lrrrr}
\toprule
Planner & Check only & Single-edit & PGR & PGR gain \\
\midrule
Original $P$ & 72 & 111 & 164 & 53 \\
State-aware $P$ & 73 & 118 & 167 & 49 \\
HyperAgents & 71 & 111 & 166 & 55 \\
DGM & 73 & 113 & 171 & 58 \\
Meta-Harness & 80 & 115 & 170 & 55 \\
GEPA & 70 & 108 & 168 & 60 \\
\bottomrule
\end{tabular}
\end{table}

\paragraph{Comparing planners with the same PGR repair.}
All six methods pass on 142 pairs and fail on 23. Exactly one method passes on 13 pairs, including three unique successes for state-aware $P$. Of the 14 gains over original $P$, 13 are pairs for which both raw plans fail and only the state-aware plan can be repaired by PGR. Of the 11 losses, five are pairs for which original $P$ passes without repair. In the exploratory difficulty breakdown, PGR passes change from 68 to 67 on simple tasks, 58 to 56 on intermediate tasks and 38 to 44 on compositional tasks, out of 72 pairs each. GEPA with PGR solves 45 compositional pairs. The prompt's positive point estimate is concentrated in this stratum. Table~\ref{tab:repair-planner-pairs} reports the full-set paired comparisons.

\begin{table}[!htp]
\centering
\caption{State-aware $P$ against each comparator with PGR fixed. Intervals are in percentage points, with task-cluster resampling conditional on the evaluated templates and checkpoints. The four baseline contrasts are exploratory.}
\label{tab:repair-planner-pairs}
\small
\begin{tabular}{lrrrrl}
\toprule
Comparator & Both pass & Only new $P$ & Only comparator & Both fail & Gap and 95\% interval \\
\midrule
Original $P$ & 153 & 14 & 11 & 38 & $+1.39$ $[-2.31,5.56]$ \\
HyperAgents & 155 & 12 & 11 & 38 & $+0.46$ $[-3.24,4.17]$ \\
DGM & 154 & 13 & 17 & 32 & $-1.85$ $[-6.02,2.31]$ \\
Meta-Harness & 158 & 9 & 12 & 37 & $-1.39$ $[-6.02,3.24]$ \\
GEPA & 153 & 14 & 15 & 34 & $-0.46$ $[-5.09,4.17]$ \\
\bottomrule
\end{tabular}
\end{table}

\paragraph{Repair component replay.}
We replayed all 1,296 method--checkpoint--task combinations and suppressed individual kinds of PGR candidate while retaining single-edit search and all fixed caps. The checks incurred in attempting to derive suppressed candidates remained charged. We also limited the individual action-chain length or the total edit radius. The largest loss for state-aware $P$ from disabling a family occurs when either terminal repairs or precondition repairs are excluded. Removing a rule can make room under the candidate limit for a different candidate. The paired changes therefore measure the net effect of each intervention in this search and need not add up. The aggregate column is descriptive because methods share tasks and some plans.

\begin{table}[!htp]
\centering
\caption{Post hoc CPU component replay on the same frozen plans. Losses and gains are paired against full PGR for state-aware $P$. Checks count deployed symbolic transitions, excluding shadow audits.}
\label{tab:repair-component-replay}
\small
\begin{tabular}{lrrrrr}
\toprule
Setting & State-aware $P$ passes & Lost & Gained & All six pass count & State-aware $P$ checks \\
\midrule
Check only & 73 & 94 & 0 & 439 & 1,616 \\
Single-edit only & 118 & 49 & 0 & 676 & 3,618 \\
Full PGR & 167 & 0 & 0 & 1,006 & 10,509 \\
Suppress precondition repair family & 149 & 20 & 2 & 899 & 12,135 \\
Suppress terminal repair family & 148 & 19 & 0 & 874 & 11,580 \\
Suppress prerequisite chains & 155 & 14 & 2 & 928 & 12,213 \\
Suppress earlier prerequisite restoration & 162 & 6 & 1 & 978 & 11,161 \\
Suppress equivalent action substitution & 166 & 1 & 0 & 1,002 & 10,481 \\
Suppress final completion and suffix edits & 154 & 13 & 0 & 915 & 11,298 \\
Suppress completion before closure & 164 & 3 & 0 & 981 & 10,654 \\
Suppress removal of unproductive steps & 162 & 6 & 1 & 997 & 10,144 \\
Limit action chains to one action & 163 & 6 & 2 & 980 & 8,360 \\
Limit total edit radius to one & 135 & 32 & 0 & 780 & 5,751 \\
Limit total edit radius to two & 152 & 16 & 1 & 935 & 9,218 \\
\bottomrule
\end{tabular}
\end{table}

\paragraph{Two paired repair traces.}
For the Qwen2.5-14B state-aware plan on confirmation task \texttt{0007}, the lid check is attempted with the drawer and lid open. PGR's sixth candidate inserts \texttt{slide\_drawer\_in} followed by \texttt{lower\_case\_lid} before the check. It satisfies the final goals in nine charged actions with 78 symbolic checks. Single-edit repair and the precondition-family ablation fail, while the goal-family ablation still passes. On task \texttt{0002}, an otherwise unfinished plan leaves the drawer open. A final \texttt{slide\_drawer\_in} completes the remaining goal after seven candidates and 58 checks. Single-edit repair and the goal-family ablation fail, while suppressing precondition repairs still passes. The verifier charges rejected actions and may accept a trajectory with them once all goals are met.

\paragraph{Remaining failures.}
Table~\ref{tab:repair-failure-audit} reports the 49 failures that remain for state-aware $P$ with PGR. The maximum realized check count is 329 of 384. The offline search computes a minimum sequence-edit witness for each original plan using the public action model and verifies it under the native execution cap. An insertion, deletion or substitution counts as one edit. These offline witnesses are outside the deployment budget, and their distance is distinct from PGR's operational radius.

\begin{table}[htbp]
\centering
\caption{Diagnostics of the 49 unresolved cases in the independent holdout. Counts in each block partition the same failures.}
\label{tab:repair-failure-audit}
\small
\begin{tabular}{@{}lr@{}}
\toprule
Diagnostic & Count \\
\midrule
Used all eight candidate slots / search ended without a certified candidate & 30 / 19 \\
Any comparator passes raw / only after PGR / no comparator passes & 7 / 19 / 23 \\
Shortest sequence-edit distance 1/2/3/4/5/6/7 & 4 / 11 / 16 / 10 / 3 / 3 / 2 \\
\bottomrule
\end{tabular}
\end{table}

\paragraph{Scope of the frozen and online comparisons.}
The frozen audit used 48 development items, 120 validation items and an 8,300-step cap per selector. Both selectors used the original planning prompt and check-only scoring. Development attempted $P/M$ edits 37/9 times for the learned-selector policy and 46/0 times for $P$-first. Each route had six local $P$ passes. Across the 120-item validation splits, constructed executors changed 654 initial passes to 626, with 35 gains and 63 losses. All 15 checkpoints selected the initial executor, which accounts for the identical 4,686/15,750 test outcomes. The 72-task confirmation changes the executor prompt and repair layer. Its results are limited to the three evaluated checkpoints and six new templates. An online stream is needed to observe changes in routing, version adoption and payback after adding shared repair.

Table~\ref{tab:historical-paired-controls} reports the cached routing controls and same-network label comparison. The paired controls isolate the specified decision or time horizon by fixing the remaining route. Width and feature encoding have no separate ablation here.

\begin{table}[H]
\centering
\small
\caption{Independent confirmation by model and baseline. Each cell reports check-only and shared-repair passes on the same 72 held-out plans. Every checkpoint is frozen. Model and baseline cells share tasks, and equivalent configurations can share plans.}
\label{tab:shared-repair-models}
\begin{tabular}{@{}lrrrr@{}}
\toprule
Model checkpoint & HyperAgents & DGM & Meta-Harness & GEPA \\
\midrule
Qwen2.5-14B-Instruct & $23\to\mathbf{59}$ & $24\to\mathbf{61}$ & $24\to\mathbf{61}$ & $19\to\mathbf{56}$ \\
Mistral Small 3.2 24B Instruct & $31\to\mathbf{64}$ & $31\to\mathbf{64}$ & $39\to\mathbf{65}$ & $36\to\mathbf{68}$ \\
OLMo 2 0325 32B Instruct & $17\to\mathbf{43}$ & $18\to\mathbf{46}$ & $17\to\mathbf{44}$ & $15\to\mathbf{44}$ \\
\bottomrule
\end{tabular}
\end{table}

\section{Experimental Plan and Decision Criteria}
\label{app:experiment-plan}

Section~\ref{sec:experiments} and Appendix~\ref{app:gpu-panel} report completed frozen, scripted, and language-model evaluations. The scripted workcell covers the immediate/deferred repair and $P\times M$ factorial controls. The prospective model streams cover fixed routes and time-selected improver swaps. The following criteria guide the remaining confirmatory online, donor-population, and cross-domain comparisons.

\paragraph{1. Does the benchmark distinguish retained capabilities?}
The frozen test in Table~\ref{tab:frozen-benchmark} matches weights, decoding, task states, skill interface and scoring. Identical test outcomes for the two PRISM-D variants trace to the same selected executor and recorded actions. To extend inference to new items at these checkpoints, resample task IDs jointly across checkpoints and group by template when it is the sampling unit. For any follow-up frozen comparison, report the selected executor, budget ledger, item-wise wins/ties/losses and per-mechanism performance. Report losses on the 110 regression probes with the actual number initially passed.

Audit the verifier on valid plans and plans with a necessary action removed. Check split overlap using normalized action and predicate structures, and report performance by mechanism and reference length to expose floor or ceiling effects. For \texttt{s026}, delete only the first action of the reference plan. Parking the still-attached stop should then fail because the gripper does not hold it. Check the rejected action, unchanged state, step charge and final goal verdict. For a transfer claim, reserve fresh templates and fork each development lineage into inherited and reset state at a common budget. Freeze updates during each probe. Compare first-attempt success on familiar and held-out mechanisms, plus old-skill retention. Reproducible diagnoses and divergent profiles at similar aggregate scores establish discrimination. An inheritance effect requires the held-out keep/reset contrast in Equation~\eqref{eq:transfer}.

\paragraph{2. When does a revision help, and what accounts for its cost?}
On fresh matched streams record task and random keys, score-lock time, parent/candidate IDs, target component, feasibility, charge by stage, acceptance, first use and subsequent task scores. Record environment steps, input/output tokens and elapsed time in their own units where available. Report development, deployment, cache setup and audit separately. Fork the same failed snapshot into immediate repair, deferral by a prespecified number of tasks, and light recovery. Each branch pays its own costs and receives its own feedback. Plot paired prefix leads and target-attainment curves. Count streams that never trail, recover within the horizon or remain behind. Separate transient and sustained recovery. To test a suspected bottleneck, replace one operation (for example, reuse a deterministic validation observation), keep the validator's acceptance checks fixed and compare end-to-end outcomes. A smaller stage bill supports a saving only in that stage. A deployment saving requires lower total cost at matched attainment, or greater attainment at the same budget.

\paragraph{Does the late improver itself repair better?}
Choose early and late checkpoints by development time before inspecting their performance. Keep lineages with no accepted change, including identical early/late improvers. Install both versions into the same reference $P$ with the same frozen notebook, failed observation, proposal budget and validator. For each fresh fault allow one proposal, then independently score the resulting $P$ and the old probes. Count rejected and missing proposals. In a separate arm allow successive $P$ patches to accumulate. Report the single-proposal difference and downstream $\Delta_M(N)$ separately. Cross notebook origin with generation and repeat on another receiving executor to test dependence on stored evidence and recipient. Report individual donors. For a population claim, sample independent donors and estimate uncertainty across donors and their recipient streams. A prespecified confidence interval with a lower bound above zero supports a held-out repair advantage under these conditions. A retention claim additionally needs its prespecified loss margin. The completed prospective model comparison uses fixed development-time cutoffs and includes donors without an accepted change. Its early and late improvers coincide for the 216 assigned donors. Vary the candidate interface on development streams and carry any resulting version contrast into a separate recipient test. The earlier three selected scripted donors support a conditional comparison.

\paragraph{3. Which routing decision explains a deployment gain?}
Pair streams by initial snapshot and task schedule. Fix the upper gate and compare its learned lower selector with the $P$-first selector. Compare both with direct $P$, feasible direct $M$, PRISM-S, and always-diagnose policies with matched lower rules. Select the strongest unpaid policy on development data. At paid roots, train matched legacy selectors with $(X,W,Z)$ or $(X,W)$ while keeping probe, proposer evidence, fees, folds and fallback identical. The held-out return difference estimates the value of supplying the trace to that selector. A learned router needs variation in which edit wins and a gain over a development-selected fixed rule. For the revised fixed selector the trace instead reaches the proposer; compare full versus masked proposer evidence under the same paid route. Net acquisition benefit requires a deployment advantage over the selected unpaid policy with diagnosis charged. Report per-stream successes, total cost, old-probe losses, diagnostic and fallback frequencies, and accepted/used $P$ and $M$ edits. The scripted workcell now crosses original/cached verification with delayed/immediate follow-on $P$ proposals. Use identical stream keys when repeating those four cells with online models and report contrasts within each cell and their interaction. Stratify the workcell analysis by horizon (3--8 or 10--14 future tasks) and reserve (12, 28 or 44 steps). Report how often both edits were feasible. For the prespecified workcell comparison the 95\% lower bound on added successes per stream must exceed zero, total deployment steps may rise by at most 1\%, and the upper bound on additional old losses may be at most 0.20 per stream. Use whole-stream resampling, and report results by training seed. Choose margins and sample sizes for new domains on development data before examining test outcomes.

\paragraph{Separating planner, repair and routing.}
The historical 15-checkpoint prompt comparison reuses the archived old prompts. The contemporaneous two-checkpoint experiment regenerates both prompts, and the independent 15-checkpoint transfer uses 360 fresh tasks. The next prompt control matches input tokens while holding the executor and model configuration fixed. Give each adapted baseline the same PGR rule, verifier and per-task budget, and compare bounded repair searches with a common task cap, candidate cap and public transitions. Predefine both a check-count and a wall-clock budget comparison. Measure raw and repaired success, task-level gains and losses, old-probe loss, model tokens and verifier work. On fresh language-model streams, cross PGR on/off with learned acquisition versus the strongest development-selected unpaid route, holding the planner, proposer, verifier and feasibility rule fixed. Within learned acquisition, also compare the two lower rules at each PGR setting. Score every assigned stream, including zero-edit streams. Log version use, timing, old-skill loss, candidate checks and model tokens separately. The model pilot and fixed-route experiments use an online adapter. A confirmatory learned-routing comparison requires new eligible development roots followed by independently held-out streams. The offline minimum-edit witnesses in Appendix~\ref{app:paired-results} are useful for selecting development stress cases, with no test witnesses supplied as input.

\paragraph{Cross-domain validity.}
The candidates in Appendix~\ref{app:embodied-families} extend the protocol to manipulation, navigation and whole-body control. For navigation, reserve unseen scenes and test blocked passages or ambiguous landmarks. Give all arms identical sensor access and charge diagnostic views before edits. Use official success and path metrics for native episodes. In humanoid tasks, freeze low-level controllers and test skill or recovery edits before evaluating direct controller changes. Report results separately for domain-specific refitting and for frozen transfer of a trained gate.

\paragraph{Comparability and uncertainty.}
For Flex-RSI and PhysRSI-eval, adapt the comparisons defined by their interfaces, namely a frozen transferred improver operating on a recipient executor, and matched retention/workspace-reset controls, respectively. Mark each as a protocol adaptation. Report their native-environment results separately from common-task comparisons. Repeat at multiple budgets and under held-out combinations of faults. Fix splits, decoding, thresholds, resource units and stopping rules on development data. Report both conditional effects among eligible failures and overall outcomes across all assigned tasks, including streams with no edits. Cluster repeated observations by the unit sampled (lineage for online tests, donor for donor-population claims) and give paired intervals and per-seed summaries.

\clearpage
\section{Candidate Embodied Task Families}
\label{app:embodied-families}

Table~\ref{tab:embodied-families} lists ten task families across six benchmarks for extending the protocol from the current manipulation testbed to new manipulation, navigation and whole-body tasks. Each comparison needs recoverable initial conditions and an independent evaluator. It will match the observations, control interface and budget within the domain and report native outcomes alongside the shared RSI metrics.

\paragraph{Manipulation and transfer.}
LIBERO provides 130 manipulation tasks. The Spatial, Object and Goal suites have ten tasks each and vary spatial relations, object identities and task goals, respectively. LIBERO-100 contains 90 shorter tasks for pretraining and ten long-horizon tasks for downstream evaluation. The latter suite is called \texttt{libero\_10} in the official implementation \citep{libero}. RoboCasa365 adds mobile household manipulation with articulated fixtures and diverse layouts. RoboTwin 2.0 adds bimanual coordination and handover \citep{robocasa365,robotwin2}. Candidate failures include incorrect referent grounding, mismatched grasp choice, premature closure and handover before the receiving arm has secured the object. Keep each benchmark's goal predicate and control interface fixed. Separate official tasks from any controlled fault variants derived from them.

\paragraph{Navigation and whole-body control.}
VLN-CE grounds directions in a continuous indoor environment, whereas Habitat ObjectNav uses a target object category \citep{vlnece,habitat,hm3dsem}. For the former, a candidate $P$ edit changes what to do when a path or instruction landmark is ambiguous. A candidate $M$ edit changes which local visual evidence is requested on future failures. HumanoidBench supplies separate locomotion and whole-body manipulation tasks \citep{humanoidbench}. A first adapter could hold whole-body controllers fixed and restrict editing to skill switching, verified motion parameters and recovery rules. This provides a defined space of possible edits and a native evaluator. Investigation of perception or direct actuator-level editing would require additional verification.

\begin{table}[htbp]
\centering
\caption{Planned benchmark coverage. Each row describes a task family rather than a separate dataset. Report each native measure and budget within its benchmark.}
\label{tab:embodied-families}
\small
\setlength{\tabcolsep}{5pt}
\begin{tabular}{@{}p{.255\linewidth}p{.257\linewidth}p{.423\linewidth}@{}}
\toprule
Task family & Candidate benchmark & Native outcome and diagnostic measures \\
\midrule
Spatial grounding & LIBERO-Spatial & Goal completion, control steps and referent errors \\
Object generalization & LIBERO-Object & Goal completion, control steps and grasp retries \\
Goal-conditioned manipulation & LIBERO-Goal & Goal completion, control and verifier work \\
Long-horizon composition & LIBERO-Long (\texttt{libero\_10}) & Whole-task completion, control steps and missed subgoals \\
Articulated mobile manipulation & RoboCasa365 & Task success, base/arm actions and runtime \\
Bimanual coordination & RoboTwin 2.0 & Task success, control steps and failed handovers \\
Instruction following & VLN-CE / R2R & Success and SPL, path length and sensing actions \\
Object-goal navigation & Habitat ObjectNav / HM3DSEM & Success and SPL, search distance and sensing actions \\
Whole-body manipulation & HumanoidBench & Native return, falls, control steps and recovery \\
Locomotion and balance & HumanoidBench & Native return, falls, control steps and recovery \\
\bottomrule
\end{tabular}
\end{table}

\paragraph{Matching across interfaces.}
Freeze the native success rule. Report native continuous outcomes when provided, and preregister a task-specific threshold if a binary completion signal is needed for Equation~\eqref{eq:objective}. Report navigation success weighted by path length (SPL), return, and measured resource usage in their own units. Use distinct held-out tasks, objects or scenes as the benchmark permits, with identical reset conditions and task schedules in each pair. Versioned checkpoints must include observations and permitted history as well as reset state. Equalize diagnostic access, physics and collision checks, and low-level controllers. The general routing and process protocol can be tested with each local verifier. Shared plan repair additionally requires inspectable plans, public state tests and reliable replay. Reserve reference trajectories and evaluator-only state for scoring unless a separate privileged comparison is declared. Test protocol portability with development fitting within each domain. Any claim about transferring a fitted router requires a separate frozen-transfer test.

\clearpage
\section{Extended Language-Model Evaluation and Replays}
\label{app:gpu-panel}
The archived experiments record each assigned task, model configuration, proposal, transition check, and scoring outcome, with input and output checksums where available. A model--task entry can share a task with entries from other checkpoints. Matched intervals resample the underlying task or stream while retaining all paired arms and the relevant fixed checkpoints. Intervals describe variation over the evaluated tasks. We use \emph{native pass} for goal attainment under the workcell scorer and \emph{strict pass} when every executed action must also be legal. Environment steps, symbolic checks, model requests, and input and output tokens retain separate units. A logical request charges a branch for its own operation even when an identical response is served from the cache.

\paragraph{Reading Figure~\ref{fig:gpu-evidence}.}
In (a), stacked bars pool paired outcomes from the four frozen baseline adaptations. A split means one to three methods pass. Checkpoint markers show the fraction of split outcomes within each of the 15 checkpoints for that mechanism. The hollow diamond marks their median. In (b), bars count proposals, candidates reaching validation, and accepted writebacks for each cohort of three model checkpoints. The inset gives the per-checkpoint proportion of proposals reaching validation. In (c), stacks show PGR outcomes and hollow markers show original-plan outcomes. Each template contributes 1,800 checkpoint--task pairs. Strict passes require all executed actions to be legal, and native passes additionally include goal-reaching trajectories with rejected actions. In (d), differences subtract the direct executor-repair route from the fixed paid-diagnosis route. The caps are 0.75, 1, and 1.25 times the nominal cap. Each covers 180 streams and 1,080 task positions across three checkpoints. Bars use the left scale for total completion differences, and the line uses the right scale for mean step differences per stream. Shading highlights guarded access in (a), writeback in (b), the largest observed strict gain in (c), and the region with fewer completions in (d).

\subsection{Frozen-plan transfer across checkpoints (M3)}

Fifteen fixed checkpoints share 360 held-out manipulation tasks, with 120 tasks in each of the three structural templates. Each checkpoint generates one plan per task with the state-aware prompt. We score the unchanged submission and its PGR repair under the same execution cap. PGR may use up to 384 symbolic transition checks and eight candidate replays. The original scorer governs acceptance and the strict scorer provides a second outcome. Task-stratified bootstrap intervals use 4,000 resamples that retain all 15 checkpoint pairs for each sampled task.

\begin{table}[!htbp]
\centering
\caption{M3 fixed-plan transfer. Counts are raw $\to$ PGR and differences are in percentage points with 95\% paired intervals. The denominator is 360 per checkpoint and 5,400 pooled. The last columns are mean input/output tokens for the shared generation and mean total checks under PGR.}
\label{tab:audit-m3}
\footnotesize
\setlength{\tabcolsep}{4pt}
\begin{tabular}{@{}lrlrlrr@{}}
\toprule
Checkpoint & Strict & Strict $\Delta$ [CI] & Native & Native $\Delta$ [CI] & Input/output & Checks \\
\midrule
Gemma 2 9B & 7\(\to\)67 & $+16.67\;[+12.78,\,+20.56]$ & 15\(\to\)126 & $+30.83\;[+26.11,\,+35.56]$ & 646.1/87.2 & 124.1 \\
Gemma 3 12B & 14\(\to\)70 & $+15.56\;[+11.94,\,+19.44]$ & 19\(\to\)128 & $+30.28\;[+25.83,\,+35.00]$ & 639.8/82.6 & 129.5 \\
Gemma 3 27B & 37\(\to\)130 & $+25.83\;[+21.39,\,+30.28]$ & 39\(\to\)175 & $+37.78\;[+33.06,\,+42.78]$ & 639.8/88.2 & 117.4 \\
Llama 2 13B & 1\(\to\)17 & $+4.44\;[+2.50,\,+6.67]$ & 1\(\to\)51 & $+13.89\;[+10.56,\,+17.50]$ & 746.1/142.9 & 159.7 \\
Llama 2 7B & 1\(\to\)19 & $+5.00\;[+3.06,\,+7.22]$ & 1\(\to\)52 & $+14.17\;[+10.83,\,+17.78]$ & 746.1/79.9 & 176.2 \\
Llama 3.1 8B & 4\(\to\)47 & $+11.94\;[+8.89,\,+15.28]$ & 11\(\to\)107 & $+26.67\;[+22.22,\,+31.11]$ & 618.3/74.7 & 134.2 \\
Mistral NeMo 12B & 6\(\to\)61 & $+15.28\;[+11.67,\,+18.89]$ & 7\(\to\)120 & $+31.39\;[+26.67,\,+36.11]$ & 627.8/60.2 & 136.8 \\
Mistral Small 24B & 62\(\to\)176 & $+31.67\;[+26.67,\,+36.67]$ & 66\(\to\)212 & $+40.56\;[+35.56,\,+45.83]$ & 629.8/79.5 & 92.7 \\
Mistral 7B & 2\(\to\)48 & $+12.78\;[+9.44,\,+16.39]$ & 5\(\to\)95 & $+25.00\;[+20.56,\,+29.44]$ & 703.7/95.1 & 145.1 \\
OLMo 2 13B & 2\(\to\)22 & $+5.56\;[+3.33,\,+8.06]$ & 2\(\to\)56 & $+15.00\;[+11.39,\,+18.61]$ & 599.3/50.1 & 168.7 \\
OLMo 2 32B & 3\(\to\)46 & $+11.94\;[+8.61,\,+15.28]$ & 10\(\to\)103 & $+25.83\;[+21.66,\,+30.28]$ & 598.3/54.2 & 133.0 \\
OLMo 2 7B & 1\(\to\)29 & $+7.78\;[+5.00,\,+10.56]$ & 2\(\to\)57 & $+15.28\;[+11.67,\,+19.17]$ & 599.3/51.5 & 161.6 \\
Qwen2.5 14B & 21\(\to\)107 & $+23.89\;[+19.72,\,+28.61]$ & 23\(\to\)163 & $+38.89\;[+33.89,\,+43.89]$ & 597.0/52.5 & 109.1 \\
Qwen2.5 32B & 61\(\to\)147 & $+23.89\;[+19.72,\,+28.33]$ & 63\(\to\)189 & $+35.00\;[+30.28,\,+40.00]$ & 597.0/72.7 & 99.3 \\
Qwen2.5 7B & 3\(\to\)50 & $+13.06\;[+9.72,\,+16.67]$ & 5\(\to\)119 & $+31.67\;[+26.94,\,+36.40]$ & 597.0/48.7 & 130.8 \\
Pooled & 225\(\to\)1036 & $+15.02\;[+13.31,\,+16.81]$ & 269\(\to\)1753 & $+27.48\;[+24.96,\,+30.11]$ & 639.0/74.7 & 134.5 \\
\bottomrule
\end{tabular}
\end{table}

Every checkpoint improves under both scoring rules (Table~\ref{tab:audit-m3}). The 811 strict rescues span 243 distinct tasks and every original strict pass is retained. Table~\ref{tab:audit-m3-template} shows the gains by template. After repair, 717 plans pass only under native scoring. Including the original replays, the frozen submissions account for 726,541 total symbolic checks.

\begin{table}[htbp]
\centering
\caption{Native and strict M3 success by held-out structural template. Each row uses 1,800 checkpoint--task pairs. Counts are raw $\to$ PGR.}
\label{tab:audit-m3-template}
\small
\begin{tabular}{@{}lrr@{}}
\toprule
Held-out template & Native passes & Strict passes \\
\midrule
Keep-open cover & $48\to532$ & $39\to285$ \\
Cradle transfer & $107\to645$ & $83\to389$ \\
Two-face indexing & $114\to576$ & $103\to362$ \\
\bottomrule
\end{tabular}
\end{table}

In task \texttt{m6c\_0561}, NeMo 12B and Gemma 2 9B raise a lid with one hand and attempt \texttt{service\_packet} while still holding it. The rejected action lacks \texttt{hand\_free}. PGR marks the sample packet, braces the lid, and then services the packet. The two repaired plans pass strictly after 10 and 11 checks. In a native-only rescue, NeMo on \texttt{m6c\_0328} reaches both terminal goals after a rejected lowering action that lacked \texttt{hand\_supporting}. These cases illustrate the two scorer outcomes on frozen submissions.

\subsection{Historical prompt bridge and matched regeneration (S1)}

The historical bridge matches 15 checkpoints and 1,050 shared tasks. It pairs archived plans from the original prompt with regenerated plans from the state-aware prompt. The two archives used different collection batches and seed settings. Paired outcome differences therefore describe the two archived plan sets. The matched regeneration separately uses the same weights, backend, explicit seed 0, action information, one generation attempt, and 192-token output cap for both prompts in each checkpoint. This experiment estimates the difference between complete prompt packages, including the change in input length. The frozen-plan comparison in Table~\ref{tab:audit-m3} fixes the prompt and plan while varying repair.

\begin{table}[!htbp]
\centering
\caption{S1 historical prompt bridge. Entries are original prompt $\to$ state-aware prompt. Each checkpoint has 1,050 tasks. The last column gives the pointwise paired difference in percentage points and its 95\% interval.}
\label{tab:audit-s1-historical}
\footnotesize
\setlength{\tabcolsep}{5pt}
\begin{tabular}{@{}lrrrrl@{}}
\toprule
Checkpoint & Raw strict & V1 strict & PGR strict & PGR native & Strict PGR $\Delta$ [CI] \\
\midrule
Gemma 2 9B & 167\(\to\)111 & 330\(\to\)203 & 434\(\to\)275 & 809\(\to\)701 & $-15.14\;[-18.00,\,-12.38]$ \\
Gemma 3 12B & 239\(\to\)152 & 372\(\to\)245 & 493\(\to\)334 & 827\(\to\)701 & $-15.14\;[-18.00,\,-12.10]$ \\
Gemma 3 27B & 536\(\to\)446 & 734\(\to\)664 & 828\(\to\)782 & 963\(\to\)946 & $-4.38\;[-7.14,\,-1.81]$ \\
Llama 2 13B & 8\(\to\)9 & 39\(\to\)35 & 107\(\to\)60 & 380\(\to\)157 & $-4.48\;[-5.90,\,-3.24]$ \\
Llama 2 7B & 9\(\to\)9 & 35\(\to\)36 & 101\(\to\)103 & 367\(\to\)371 & $+0.19\;[-0.19,\,+0.57]$ \\
Llama 3.1 8B & 85\(\to\)59 & 151\(\to\)108 & 242\(\to\)194 & 588\(\to\)547 & $-4.57\;[-7.05,\,-2.10]$ \\
Mistral NeMo 12B & 237\(\to\)178 & 394\(\to\)297 & 494\(\to\)393 & 876\(\to\)802 & $-9.62\;[-12.67,\,-6.57]$ \\
Mistral Small 24B & 593\(\to\)636 & 780\(\to\)785 & 877\(\to\)852 & 986\(\to\)1014 & $-2.38\;[-4.95,\,+0.10]$ \\
Mistral 7B & 71\(\to\)56 & 122\(\to\)95 & 196\(\to\)142 & 637\(\to\)565 & $-5.14\;[-7.71,\,-2.57]$ \\
OLMo 2 13B & 29\(\to\)29 & 80\(\to\)85 & 148\(\to\)148 & 471\(\to\)509 & $+0.00\;[-2.10,\,+2.10]$ \\
OLMo 2 32B & 93\(\to\)58 & 177\(\to\)123 & 272\(\to\)208 & 690\(\to\)629 & $-6.10\;[-8.57,\,-3.62]$ \\
OLMo 2 7B & 23\(\to\)16 & 79\(\to\)65 & 144\(\to\)127 & 461\(\to\)412 & $-1.62\;[-3.52,\,+0.38]$ \\
Qwen2.5 14B & 444\(\to\)411 & 591\(\to\)535 & 704\(\to\)639 & 935\(\to\)925 & $-6.19\;[-9.24,\,-3.14]$ \\
Qwen2.5 32B & 786\(\to\)711 & 908\(\to\)825 & 944\(\to\)881 & 1035\(\to\)1028 & $-6.00\;[-8.38,\,-3.62]$ \\
Qwen2.5 7B & 198\(\to\)164 & 335\(\to\)274 & 457\(\to\)363 & 780\(\to\)740 & $-8.95\;[-11.90,\,-6.10]$ \\
Pooled & 3518\(\to\)3045 & 5127\(\to\)4375 & 6441\(\to\)5501 & 10805\(\to\)10047 & $-5.97\;[-6.61,\,-5.31]$ \\
\bottomrule
\end{tabular}
\end{table}

Across the 15 historical checkpoint pairs, raw native passes are \(4{,}686\to4{,}446\) and V1 native passes are \(7{,}586\to7{,}111\). Under the state-aware prompt alone, reusing its frozen submissions gives \(3{,}045\to4{,}375\to5{,}501\) strict passes from raw scoring through V1 and PGR. The 2,456 PGR strict rescues preserve all original strict passes. Across those 15,750 state-aware submissions, 2,048 have zero replay steps and 9,256 incur extra checks under PGR. The latter average 83.23 extra checks. Historical intervals retain all conditions and checkpoints for each task within the four task-mechanism strata.

\begin{table}[!htbp]
\centering
\caption{S1 matched regeneration. Entries are original $\to$ state-aware. All intervals are pointwise 95\% task-paired intervals in percentage points.}
\label{tab:audit-s1-matched}
\footnotesize
\setlength{\tabcolsep}{4pt}
\begin{tabular}{@{}llrrlrl@{}}
\toprule
Checkpoint & Scoring & Pairs & Strict & Strict $\Delta$ [CI] & Native & Native $\Delta$ [CI] \\
\midrule
Qwen2.5 14B & Raw & 1050 & 446\(\to\)418 & $-2.67\;[-5.43,\,+0.00]$ & 516\(\to\)528 & $+1.14\;[-1.71,\,+3.90]$ \\
 & V1 & 1050 & 590\(\to\)536 & $-5.14\;[-8.00,\,-2.38]$ & 731\(\to\)714 & $-1.62\;[-4.10,\,+0.95]$ \\
 & PGR & 1050 & 702\(\to\)633 & $-6.57\;[-9.43,\,-3.71]$ & 932\(\to\)917 & $-1.43\;[-3.33,\,+0.48]$ \\
Gemma 3 12B & Raw & 1050 & 239\(\to\)152 & $-8.29\;[-10.48,\,-6.10]$ & 358\(\to\)283 & $-7.14\;[-9.71,\,-4.57]$ \\
 & V1 & 1050 & 373\(\to\)247 & $-12.00\;[-14.57,\,-9.43]$ & 601\(\to\)491 & $-10.48\;[-13.05,\,-7.81]$ \\
 & PGR & 1050 & 495\(\to\)335 & $-15.24\;[-18.19,\,-12.19]$ & 829\(\to\)703 & $-12.00\;[-14.38,\,-9.71]$ \\
Pooled & Raw & 2100 & 685\(\to\)570 & $-5.48\;[-7.29,\,-3.76]$ & 874\(\to\)811 & $-3.00\;[-4.95,\,-1.05]$ \\
 & V1 & 2100 & 963\(\to\)783 & $-8.57\;[-10.52,\,-6.67]$ & 1332\(\to\)1205 & $-6.05\;[-7.81,\,-4.24]$ \\
 & PGR & 2100 & 1197\(\to\)968 & $-10.90\;[-13.05,\,-8.71]$ & 1761\(\to\)1620 & $-6.71\;[-8.29,\,-5.14]$ \\
\bottomrule
\end{tabular}
\end{table}

\begin{table}[!htbp]
\centering
\caption{Mean tokens per plan in the matched prompt regeneration. Entries are original $\to$ state-aware. The last column gives the paired mean difference and its 95\% interval.}
\label{tab:audit-s1-token}
\small
\setlength{\tabcolsep}{4pt}
\begin{tabular}{@{}lrrrl@{}}
\toprule
Checkpoint & Input & Output & Total & Total $\Delta$ [CI] \\
\midrule
Qwen2.5 14B & 809.54\(\to\)922.54 & 82.00\(\to\)69.26 & 891.54\(\to\)991.80 & $+100.26\;[+99.51,\,+101.00]$ \\
Gemma 3 12B & 1010.75\(\to\)1123.75 & 125.29\(\to\)131.68 & 1136.04\(\to\)1255.43 & $+119.39\;[+118.25,\,+120.59]$ \\
Pooled & 910.14\(\to\)1023.14 & 103.65\(\to\)100.47 & 1013.79\(\to\)1123.62 & $+109.83\;[+109.16,\,+110.49]$ \\
\bottomrule
\end{tabular}
\end{table}

Each matched prompt has 2,100 model--task entries on the same 1,050 tasks. Four thousand stratified resamples keep both checkpoints and both prompts together for each sampled task. The strict post-PGR gap of 229 comprises 115 raw-plan passes and 114 fewer strict PGR rescues under the state-aware prompt. Both prompts retain every strict pass when applying PGR. On Gemma 3 12B, 149 and 199 plans have zero replay steps with the original and state-aware prompt, respectively. These plans use the full 192 output tokens. The corresponding length stop counts are 165 and 220. Among the 834 Gemma tasks with nonzero replay under both prompts, strict post-PGR passes are \(466\to333\). This last count describes that selected subset. Qwen2.5 14B has zero such non-replay plans under either prompt. The total checks per plan are \(39.70\to43.43\) on Qwen and \(28.46\to39.49\) on Gemma.

\subsection{Prompt-component ablations (A12)}

The three-checkpoint panel reuses the 1,080 sealed original plans under the full prompt, with 360 tasks per checkpoint. Each of three variants regenerates 1,080 plans with the same task, action information, checkpoint, generation attempts, and output cap. Replacing backward precondition reasoning with ordinary drafting, removing stepwise forward checks, and removing the joint terminal check while preserving the step-limit check produces the respective variants. Token lengths vary with the instructions. The task-stratified 4,000-resample intervals retain checkpoints and variants together.

\begin{table}[!htbp]
\centering
\caption{A12 matched component ablation. Counts are full $\to$ ablated. PGR differences are in percentage points with pointwise 95\% paired intervals. Input differences are mean tokens.}
\label{tab:audit-a12}
\footnotesize
\setlength{\tabcolsep}{4pt}
\begin{tabular}{@{}llrrlr@{}}
\toprule
Checkpoint & Omitted component & Raw strict & PGR strict & PGR $\Delta$ [CI] & Input $\Delta$ \\
\midrule
Mistral Small 24B & Backward reasoning & 62\(\to\)70 & 176\(\to\)173 & $-0.83\;[-5.00,\,+3.33]$ & -12.00 \\
 & Forward checks & 62\(\to\)71 & 176\(\to\)170 & $-1.67\;[-5.28,\,+1.94]$ & -29.00 \\
 & Joint terminal check & 62\(\to\)65 & 176\(\to\)173 & $-0.83\;[-3.89,\,+2.22]$ & -9.00 \\
OLMo 2 32B & Backward reasoning & 3\(\to\)3 & 46\(\to\)45 & $-0.28\;[-3.06,\,+2.50]$ & -11.00 \\
 & Forward checks & 3\(\to\)2 & 46\(\to\)47 & $+0.28\;[-2.50,\,+3.06]$ & -29.00 \\
 & Joint terminal check & 3\(\to\)3 & 46\(\to\)43 & $-0.83\;[-2.78,\,+0.83]$ & -9.00 \\
Qwen2.5 14B & Backward reasoning & 21\(\to\)32 & 107\(\to\)130 & $+6.39\;[+2.50,\,+10.28]$ & -11.00 \\
 & Forward checks & 21\(\to\)24 & 107\(\to\)122 & $+4.17\;[+0.56,\,+8.06]$ & -29.00 \\
 & Joint terminal check & 21\(\to\)24 & 107\(\to\)112 & $+1.39\;[-1.67,\,+4.44]$ & -9.00 \\
Pooled & Backward reasoning & 86\(\to\)105 & 329\(\to\)348 & $+1.76\;[-0.65,\,+4.07]$ & -11.33 \\
 & Forward checks & 86\(\to\)97 & 329\(\to\)339 & $+0.93\;[-1.11,\,+3.06]$ & -29.00 \\
 & Joint terminal check & 86\(\to\)92 & 329\(\to\)328 & $-0.09\;[-1.57,\,+1.39]$ & -9.00 \\
\bottomrule
\end{tabular}
\end{table}

The three pooled strict post-PGR intervals include zero. Pooled native post-PGR differences are \(+2.50\) \([+0.28,+4.63]\), \(+2.04\) \([-0.09,+4.17]\) and \(+0.93\) \([-0.74,+2.50]\) points in the same order. Mean check differences are \(-2.14,+1.54,-1.51\). The Qwen2.5 14B strict contrasts for the first two omissions are positive on this panel. The comparisons reflect the whole prompt variants and are exploratory.

\subsection{Improver acquisition and one-proposal transfer (E5)}

Each checkpoint has 36 prospectively timed donor streams and 60 assigned receiver streams. A donor runs fixed \(P_0\) and may edit \(M\) after a locked failure. The early and late checkpoints are the initial state and the state after the sixth scheduled task. Receiver arms share the failed record, \(P_0\), an empty notebook, remaining budget, and seeds. Each arm makes up to one \(P\) proposal, verifies it and independently replays the receiver. The old suite uses separate copies. The full crossed design keeps all donors and all naturally failed receiver roots.

\begin{table}[!htbp]
\centering
\caption{E5 donor events and receiver counts. Funnel columns within a cell are routes/proposals/candidates/testing/commits. Receiver outcomes are per arm. Old losses are divided by probes initially passing. OLMo 2 7B has zero initially passing probes.}
\label{tab:audit-e5}
\footnotesize
\setlength{\tabcolsep}{4pt}
\begin{tabular}{@{}lrrrrrr@{}}
\toprule
Checkpoint & Initial pass/fail & Donor funnel & Pairs & Replay passes & Old losses & Donor/root steps \\
\midrule
Qwen2.5 14B & 3/57 & 142/142/2/2/0 & 2,052 & 0 & 0/10,260 & 2,132/535 \\
OLMo 2 32B & 1/59 & 207/185/56/56/0 & 2,124 & 0 & 0/4,248 & 3,184/527 \\
Mistral Small 24B & 4/56 & 115/107/28/28/0 & 2,016 & 72 & 0/10,080 & 2,540/527 \\
Qwen2.5 32B & 6/54 & 97/97/0/0/0 & 1,944 & 36 & 36/7,776 & 1,929/579 \\
OLMo 2 13B & 0/60 & 201/201/0/0/0 & 2,160 & 0 & 0/2,160 & 2,163/525 \\
OLMo 2 7B & 0/60 & 212/212/0/0/0 & 2,160 & 0 & -- & 2,058/488 \\
Pooled & 14/346 & 974/944/86/86/0 & 12,456 & 108 & 36/34,524 & 14,006/3,181 \\
\bottomrule
\end{tabular}
\end{table}

The 216 donor streams preserve the same \(M_0\) in both arms. Both arms make 12,456 valid receiver proposals, accept 108, and pass 108 fresh replays. They each charge 234,036 deployment steps and 1,080,900 old-probe steps. Deduplicating within each checkpoint and receiver under the same version leaves 346 distinct workflows, with 346 valid proposals, three accepted edits and three fresh passes. One of 959 initially passing old probes regresses. Unique workflows account for 6,501 deployment steps and 30,025 old-probe steps. Repeated crossing enumerates exposures to a fixed version. The zero paired version contrast reflects identical versions.

The logs localize two bottlenecks. All 510 \(M\) proposals at the three additional checkpoints return valid \(P\) hint names outside the \(M\) rule registry. Qwen2.5 32B returns \texttt{resources} 65 times and \texttt{short} 32 times, OLMo 2 13B returns \texttt{order} 201 times, and OLMo 2 7B returns \texttt{resources} 212 times. These proposals use 153,629 input and 3,060 output logical tokens. The other three checkpoints produce 86 \(M\) candidates. Auditing both downstream \(P\) proposal requests with fixed evidence and seeds shows identical parsed \(P\) rules and identical anchor replay requests in all 86 comparisons. In 81 pairs both fail the anchor. In five pairs both pass the anchor and guard. The test accepts edited \(M\) only if its branch passes and the parent branch fails. This condition stays false under identical downstream rules. At the archived snapshots, duplicated validator work with identical parsed rules accounts for 1,624 of 1,796 validation steps and 194,778 of 234,991 validation logical tokens. These are ledger amounts for those fixed snapshots. Runtime savings and any effects from reallocating budget to later tasks require a deployment comparison.

The one successful Qwen2.5 32B receiver among 54 distinct failures applies \texttt{surface\_preparation=resources}. It passes the anchor, its retained guard, and fresh replay. An independent old probe \texttt{m6c\_0019} subsequently fails with an unmet drying-spacer prerequisite. OLMo 2 32B and 13B have zero one-proposal successes among 59 and 60 distinct failures, respectively. These are fixed-recipient results on current-task recovery.

\subsection{Sequential transfer and actual use (M8)}

The longitudinal design freezes each transplanted \(M\) and tracks the next five scheduled task positions. Both arms share the locked root, initial \(P_0\), empty notebook, remaining budget, and exogenous keys. Failure can trigger a \(P\) repair. Positions after budget exhaustion stay assigned. A use event is the first later planning call that actually reads an applicable committed rule. The three fixed checkpoints keep the same \(M_0\) in all early and late donor snapshots. Each arm has 6,192 crossed trajectories and 30,960 positions, with 1,188 native passes, 504 writes and 504 actual uses, and 108 regressions among 24,588 initially passing old probes. Deployment costs 562,680 environment steps per arm, with 533,196 further steps for independent old probes.

\begin{table}[!htbp]
\centering
\caption{M8 sequential transfer. Crossed outcomes describe either arm. The final four columns merge identical versions within each checkpoint and recipient. Old-loss rates in the last column condition on trajectories with an actual write and use.}
\label{tab:audit-m8}
\footnotesize
\setlength{\tabcolsep}{4pt}
\begin{tabular}{@{}lrrrrrrr@{}}
\toprule
Checkpoint & Crossed flows/slots & Passes & Writes/uses & Unique flows & Writes & First-use pass & Old loss \\
\midrule
Mistral Small 24B & 2,016/10,080 & 720 & 360/360 & 56 & 10 & 0/10 & 0/50 \\
OLMo 2 32B & 2,124/10,620 & 144 & 72/72 & 59 & 2 & 0/2 & 1/4 \\
Qwen2.5 14B & 2,052/10,260 & 324 & 72/72 & 57 & 2 & 0/2 & 2/10 \\
Pooled & 6,192/30,960 & 1,188 & 504/504 & 172 & 14 & 0/14 & 3/64 \\
\bottomrule
\end{tabular}
\end{table}

After deduplication, 14 trajectories with a \(P\) write pass 6 of their 70 scheduled slots and lose 3 of 64 previously passing old probes. Their 14 first-use slots all fail. The other 158 trajectories pass 27/790 and lose 0/619 old probes. A slot anywhere in a five-task suffix may precede the write. Conditioning on a write changes the recipient mix, trigger times, and costs. A causal effect of writing \(P\) needs an intervention that permits or forbids that write from the same affordable snapshot.

At shared receiver \texttt{m6c-evaluation-045}, OLMo selects \texttt{chains} and Mistral selects \texttt{order}. Both candidates pass replay of task five after its score remains locked, and neither completes task six at first use. OLMo attempts to engage a prop before the cover is raised and supported. Mistral attempts strip service before the prop supports the lid. One OLMo old probe loses a previous pass. Both checkpoints use the same fixed-recipient protocol.

\subsection{Fixed routing controls and budget sensitivity (M7, A3, A6, A9)}

We use three fixed checkpoints on the same 60 held-out streams, with 360 assigned task positions per arm and checkpoint. A fixed static continuation performs no edits. Direct \(P\) may propose a change after a failure. The \(M\)-then-\(P\) control first attempts \(M\) at a feasible failure, then uses \(P\) on later failures. Paid diagnosis always pays for an available diagnostic replay before using the prescribed \(P\) edit. The full and blinded paid arms vary exposure of the paid evidence to the proposer. These are exploratory fixed-policy controls, with a distinct learned-gate confirmatory design below.

\begin{table}[!htbp]
\centering
\caption{Exploratory workcell controls. Each cell gives native passes / environment steps / symbolic checks / old losses. There are 360 task positions per arm. The default budget is \(b\).}
\label{tab:audit-controls}
\footnotesize
\setlength{\tabcolsep}{6pt}
\begin{tabular}{@{}lrrr@{}}
\toprule
Control arm & Mistral Small 24B & OLMo 2 32B & Qwen2.5 14B \\
\midrule
Static, raw & 24 / 3,111 / 3,111 / 0 & 5 / 3,087 / 3,087 / 0 & 13 / 3,160 / 3,160 / 0 \\
Static + PGR & 161 / 3,266 / 41,406 / 0 & 83 / 3,165 / 52,830 / 0 & 139 / 3,306 / 43,642 / 0 \\
Direct $P$, raw & 24 / 5,874 / 3,105 / 0 & 5 / 5,943 / 3,087 / 1 & 13 / 6,072 / 3,160 / 2 \\
Direct $P$ + PGR & 161 / 5,068 / 41,406 / 0 & 83 / 5,492 / 52,830 / 0 & 139 / 5,322 / 43,642 / 0 \\
Try $M$ then $P$, raw & 23 / 5,725 / 3,111 / 0 & 5 / 5,816 / 3,087 / 1 & 13 / 5,520 / 3,160 / 2 \\
Try $M$ then $P$ + PGR & 161 / 4,904 / 41,406 / 0 & 83 / 5,363 / 52,830 / 0 & 139 / 4,709 / 43,642 / 0 \\
Paid $P$, raw & 25 / 8,131 / 3,085 / 0 & 5 / 8,341 / 3,074 / 0 & 13 / 8,423 / 3,153 / 5 \\
Paid $P$ + PGR & 161 / 6,706 / 41,406 / 0 & 82 / 7,551 / 52,820 / 0 & 139 / 7,123 / 43,583 / 1 \\
Paid $P$, blinded, raw & 24 / 8,152 / 3,091 / 0 & 5 / 8,341 / 3,074 / 0 & 12 / 8,423 / 3,149 / 2 \\
Paid $P$, blinded + PGR & 161 / 6,721 / 41,406 / 0 & 82 / 7,551 / 52,820 / 0 & 139 / 7,119 / 43,642 / 0 \\
Direct $P$ + PGR, $0.75b$ & 161 / 5,053 / 41,406 / 0 & 83 / 5,446 / 52,830 / 0 & 139 / 5,297 / 43,642 / 0 \\
Paid $P$ + PGR, $0.75b$ & 155 / 6,401 / 41,565 / 0 & 74 / 6,988 / 51,450 / 0 & 134 / 6,756 / 43,399 / 1 \\
Direct $P$ + PGR, $1.25b$ & 161 / 5,068 / 41,406 / 0 & 83 / 5,492 / 52,830 / 0 & 139 / 5,322 / 43,642 / 0 \\
Paid $P$ + PGR, $1.25b$ & 161 / 6,732 / 41,406 / 0 & 83 / 7,610 / 52,830 / 0 & 139 / 7,174 / 43,583 / 1 \\
\bottomrule
\end{tabular}
\end{table}

Pooled paired intervals resample the 60 task streams 4,000 times and keep the three checkpoints together. Static + PGR adds 341 native passes over 1,080 positions (\(+31.57\) points, 95\% interval \([28.89,34.26]\)), with 714.00 extra symbolic checks and 2.11 extra environment steps per stream. Once PGR is in place, all three of static, direct \(P\), and \(M\)-then-\(P\) yield the same outcomes position by position. The direct \(P\) arm makes 589 proposals and 589 validations with zero commits, incurring 6,145 environment steps over static. Moving the first eligible attempt to \(M\) triggers 180 proposals and 40 \(M\) validations, with zero \(M\) commits.

The visible-evidence paid policy and direct \(P\) both use PGR in the three budget contrasts. The respective direct-to-paid scores are \(383\to363\), \(383\to382\), and \(383\to383\) at \(0.75b,b,1.25b\), each over 1,080 slots. The paired differences in passing rate are \(-1.85\), \(-0.09\), and \(0.00\) points, with respective 95\% intervals \([-2.87,-1.02]\), \([-0.28,0.00]\), and \([0.00,0.00]\). Paid diagnosis adds \(24.16,30.54,31.30\) mean environment steps per stream. At \(0.75b\), paid diagnosis leaves less budget at all 20 mismatched positions, including four that never start, and 17 are at the sixth task. At the reference budget the diagnosis itself costs 5,640 steps pooled. Changes in the other ledger stages give a net difference of 5,498 steps.

The evidence-only fork fixes \(P\) routing and starts at the same already-paid snapshot with 60 roots per checkpoint. Over 892 later positions for 180 model--failure pairs, exposed evidence passes 34 positions and hidden evidence passes 35, for \(-0.11\) points (95\% interval \([-0.34,0.00]\)). Exposed and hidden counts are \(20/296\) and \(21/296\) for Mistral, \(4/299\) for both OLMo arms, and \(10/297\) for both Qwen arms. This fork estimates the evidence contrast under fixed \(P\). The whole-policy budget contrast includes the cost of collecting the evidence.

\subsection{Budget-matched search and strictly legal replay (M4, S2)}

The budget-matched M4 replay crosses the same new-template submissions with caps of 48, 96, 192, or 384 checks and two text-edit radii. Each condition covers 6,480 paired model--configuration--task records with 360 tasks, three fixed checkpoints, six labeled planner configurations, and up to eight candidate replays. Scoring and in-search acceptance follow the native verifier. The 4,000 bootstrap replicates resample tasks within each template and retain all configurations for each sampled task. At radius three the PGR minus prefix search difference is \(+14.06\) points \([11.96,16.33]\) at 48 checks, \(+3.44\) \([1.53,5.40]\) at 192 checks and \(-2.48\) \([-4.12,-0.96]\) at 384 checks. With unrestricted radius, the corresponding extremes are \(+10.96\) \([8.63,13.32]\) and \(-48.41\) \([-52.05,-45.02]\). The realized average checks at 384 are \(111.2/230.8\) with shared radius three and \(110.1/140.1\) with unrestricted radius, PGR/ prefix search.

\begin{table}[!htbp]
\centering
\caption{Pass counts, PGR / generic prefix search. Both M4 columns use 6,480 records and native scoring. The two S2 columns use strict scoring on 864 historical plans and 3,255 controlled omissions, respectively, with the shortest-step limit.}
\label{tab:audit-search}
\small
\setlength{\tabcolsep}{7pt}
\begin{tabular}{@{}rrrrr@{}}
\toprule
Checks & M4 unrestricted & M4 radius 3 & S2 historical & S2 omissions \\
\midrule
48 & 2,003/1,293 & 1,983/1,072 & 469/386 & 3,110/733 \\
96 & 2,602/2,804 & 2,536/1,853 & 528/542 & 3,234/1,765 \\
192 & 2,920/4,693 & 2,802/2,579 & 538/615 & 3,251/2,814 \\
384 & 2,956/6,093 & 2,844/3,005 & 540/696 & 3,251/3,205 \\
\bottomrule
\end{tabular}
\end{table}

The S2 audit reruns 154,368 paired comparisons across four historical batches and a grid over scoring rules, step limits, check caps and edit radii. For the 864-plan primary slice, the 48-check comparison under strict acceptance gives 469 versus 386 (\(+9.61\) points, simultaneous 95\% interval \([0.23,18.98]\)) and the 384-check comparison gives 540 versus 696 (\(-18.06\) points, \([-27.43,-8.68]\)). At 384 checks and the shortest limit plus two steps, applying strict acceptance inside search yields 631 and 723 strict passes, while using native acceptance and strictly rescoring its final choices yields 525 and 673. Sharing radius three changes the strict count to 630 and 611.

A positive control constructs 3,255 distinct task and damaged-plan pairs across the 360 tasks by deleting one necessary action from a shortest legal plan. Independent replay verifies failure after deletion and verifies the inverse insertion. Both methods use radius one and at most eight candidates in the reported slice. The task-weighted PGR advantage is \(+68.28\) points \([64.93,71.62]\) at 48 checks and \(+1.02\) \([-2.32,4.36]\) at 384 checks, with simultaneous 95\% intervals. This control measures local repair coverage on known single-omission faults. The replay budgets count verifier work.

\subsection{Integration pilots and confirmatory readiness (M5, M6)}

The Qwen2.5-3B integration pilot crosses PGR with direct \(P\) versus learned diagnostic acquisition, with \(M\) frozen. The larger pilot has nine development and nine evaluation streams of four tasks. The short-stream pilot uses six development and six evaluation streams of two tasks. For the two routing choices alike, PGR changes pass counts from 5 to 19 of 36 in the larger pilot and from 1 to 12 of 12 in the short pilot. A version write after a locked failure in the short pilot is visible to the next planning call. Independent auditing aligns 192 arm--task positions with task keys, locks, candidate validation and resource charges. With the registered chat template, the two Llama 2 engineering reruns additionally align 36 arm--stream records and 144 locked task positions. No edit in those reruns passes the commit test. These experiments audit the execution and logging pipeline.

\begin{table}[!htbp]
\centering
\caption{Prespecified M6 development eligibility. Thresholds are three roots with distinct light/paid outcomes and eight roots with both edits feasible.}
\label{tab:audit-m6}
\small
\setlength{\tabcolsep}{4pt}
\begin{tabular}{@{}lrr@{}}
\toprule
Checkpoint & Distinct $L/F$ outcomes & Jointly feasible $P/M$ \\
\midrule
Qwen2.5 7B & 2 & 36 \\
Qwen2.5 14B & 2 & 36 \\
Qwen2.5 32B & 1 & 35 \\
OLMo 2 7B & 0 & 36 \\
OLMo 2 13B & 0 & 36 \\
OLMo 2 32B & 0 & 36 \\
Mistral Small 24B & 1 & 35 \\
\bottomrule
\end{tabular}
\end{table}

M6 assigns 36 development, 12 calibration, and 60 confirmation streams per checkpoint. The prespecified paired test compares D with B and then with C if eligible. All seven checkpoints meet joint edit feasibility and miss the threshold for distinct light and paid outcomes. Consequently, no checkpoint enters confirmation. Frozen replays, fixed-route controls, and the pilot assess the individual components.

\end{document}